\documentclass[10pt,twocolumn,letterpaper]{article}
\usepackage[letterpaper,top=0.88in,bottom=0.90in,left=0.81in,right=0.81in]{geometry}
\usepackage{amsmath,txfonts,graphicx,microtype,caption,titlesec,url,booktabs,adjustbox,hyperref}
\titleformat{\section}{\normalfont\large\bfseries}{\thesection.}{0.35em}{}
\titleformat{\subsection}{\normalfont\normalsize\bfseries}{\thesubsection.}{0.35em}{}
\titlespacing*{\section}{0pt}{9pt plus 2pt minus 1pt}{5pt}
\titlespacing*{\subsection}{0pt}{7pt plus 2pt minus 1pt}{4pt}
\hypersetup{hidelinks,pdftitle={When Visual Facts Do Not Compose: Diagnosing and Repairing Evidence Use in Vision-Language Models},pdfauthor={Junhao Zhang}}
\begin{document}
\raggedbottom
\lefthyphenmin=2\relax
\righthyphenmin=3\relax
\twocolumn[\begin{center}\vspace*{0.18in}{\Large\bfseries When Visual Facts Do Not Compose:\\ Diagnosing and Repairing Evidence Use in Vision-Language Models\par}\vspace{11pt}{\normalsize Junhao Zhang\par}\vspace{3pt}{\normalsize University of Chinese Academy of Sciences\par}\vspace{16pt}\end{center}]
\section*{Abstract}
Vision-language models (VLMs) can correctly recognize individual visual facts yet fail to compose them into a correct answer. To investigate this gap, we introduce SideBind, a controlled diagnostic task that preserves natural multi-object scenes while restricting question dependencies. Substantial compositional failures persist even when the required facts are independently reported correctly, and we observe a similar gap in GQA-Sub reasoning chains. More strikingly, when sufficient textual facts are provided, adding the consistent original image reduces Qwen3.5-4B accuracy by 25.3 percentage points on a SideBind diagnostic cohort; most induced errors return the non-target object's true color. From these diagnostics, we derive an evidence-path design principle: separate evidence acquisition from use, explicitly resolve the target, and constrain the evidence delivered to the answer. Object-Centric Repair is a training-free realization of this principle, testing whether changing the evidence path alleviates the diagnosed failures. It improves composition across six visual backbones on SideBind, recovers most diagnosed failures, and transfers to adapted PACO and MultihopSpatial tasks. By linking behavioral diagnosis to design and validation, our study highlights selective evidence use as a direction for reliable and diagnosable visual reasoning.
\section{Introduction}
\begin{figure}[!t]\centering\includegraphics[width=\linewidth]{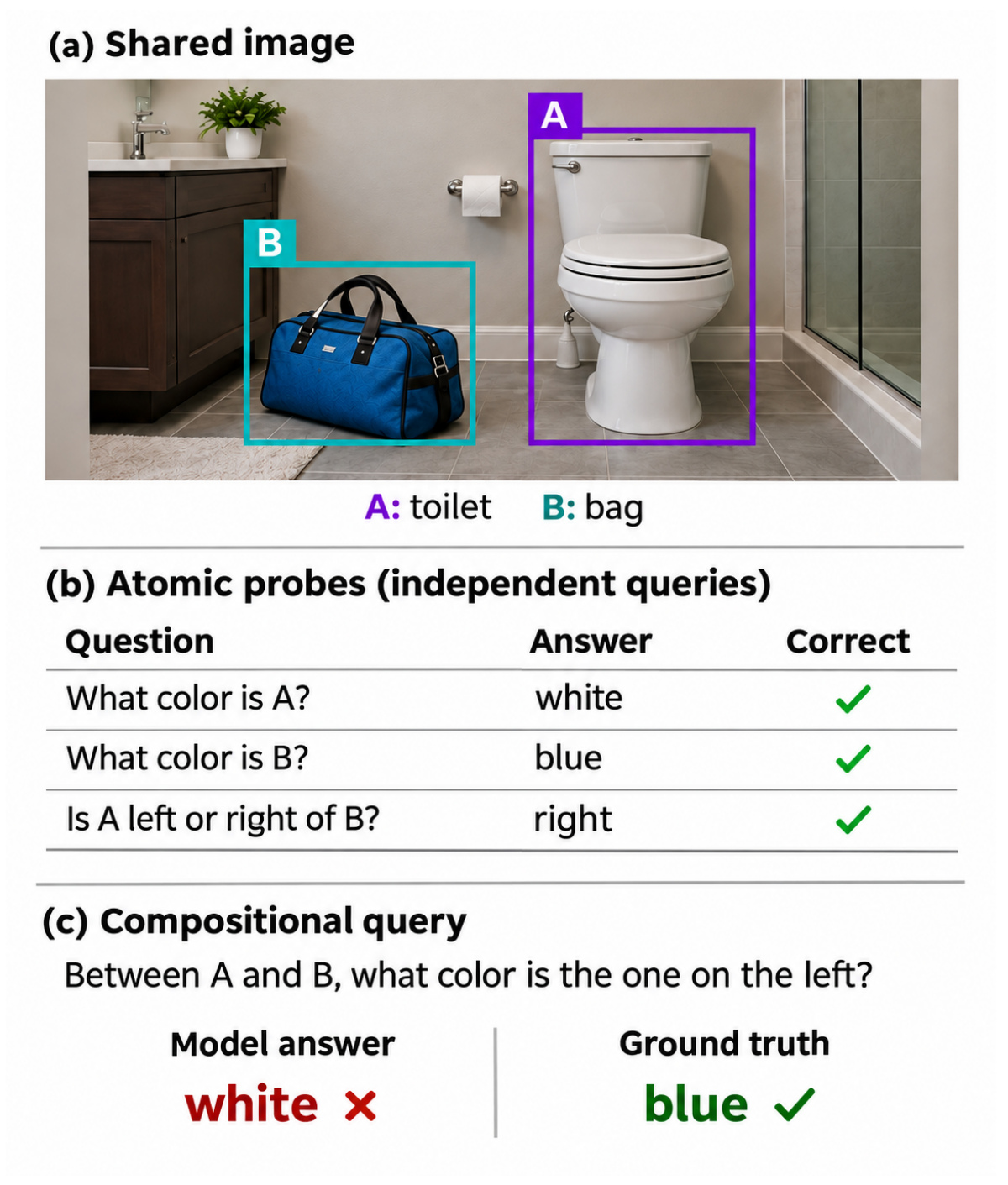}\caption{\textbf{A true fact about the wrong object.} Separate atomic probes elicit both colors and the spatial relation correctly. The composition query returns the toilet's color rather than the bag's. Boxes and letters illustrate the referents; they are not model inputs.}\label{fig:1}\end{figure}

The toilet is white, the bag is blue, and the toilet is to the right of the bag. A vision-language model (VLM) reports all three facts correctly when asked about them separately (Fig.~\ref{fig:1}). Yet when asked for the color of the object on the left, it answers white. The answer is not unrelated to the scene: it is the true attribute of the wrong object. The question requires a spatial role to be associated with an object and the corresponding attribute to be retrieved. Accurate recognition of the constituent facts alone does not establish that these associations will survive their composition.

Visual search, executable programs, and tool-using agents offer increasingly flexible ways to acquire visual evidence \cite{ref12,ref34,ref37,ref54,ref55}. Yet the example in Fig.~\ref{fig:1} raises a question: once the relevant facts are available, how reliably can they be used?

This distinction is difficult to assess with aggregate task scores. A wrong answer may follow from a missed object, an incorrect attribute, a mistaken spatial relation, or an unsuccessful combination of otherwise reportable facts.
Conversely, a model can obtain the right answer despite an incorrect intermediate judgment. Comparing average atomic and compositional accuracies does not distinguish these possibilities, because it does not reveal whether the successes and failures occur on the same examples. Recent studies distinguish compositional integration from primitive recognition \cite{ref47} and show that encoded visual information need not reliably influence answers \cite{ref36,ref49}. We ask a complementary question at the instance level: whether composition fails when its individual prerequisites can be reported correctly, and how the availability and presentation of those facts affect the answer.

Our goal is to diagnose which aspects of evidence use limit composition, rather than measure the difficulty of increasingly complex questions. SideBind therefore retains natural multi-object images but restricts each question to two named referents with distinct colors. This controls the required associations without simplifying the visual scene. Qwen3.5-4B fails on nearly one third of questions with all three prerequisites correct, and a substantial gap persists even with correct target-identity probes. Strong API models and GQA-Sub chains extend the diagnosis to other models and compositions involving intermediate referents and relations.

The conditional result leaves an important question unresolved. Facts elicited by independent probes need not have been retrieved during the composition call: the model might fail to access them, or it might fail to use them once available. We therefore remove the requirement to recover the necessary facts from the image by providing them explicitly as text. With the textual evidence held fixed, adding the original, consistent image can make a previously correct answer wrong. The majority of such errors in Qwen3.5-4B reproduce the non-target object's color. Moreover, changing how the facts and entities are presented alters which cases fail. These observations shift attention from recognition alone to the reliability of evidence selection and association.

The diagnosis guides evidence-path design: separate fact acquisition from composition, explicitly associate the target with its attribute, and restrict evidence delivery after resolution. Object-Centric Repair is a concrete realization of this principle. Its shared workflow separates control and visual execution, acquiring object facts, resolving the target geometrically, and delivering a compact state to an image-free answer call. We test the design across frozen backbones, adapted PACO and MultihopSpatial tasks, and previously diagnosed failures. Explicit intermediate states also reveal remaining performance bottlenecks. The intervention thus translates behavioral diagnosis into guidance for system design.

Our contributions are threefold: (i) a controlled diagnosis of the visual composition gap in natural scenes and its extension to GQA-Sub chains; (ii) sufficient-evidence and presentation interventions that expose difficulties in target-specific evidence use; and (iii) a diagnosis-derived principle for evidence-path design, instantiated and tested through Object-Centric Repair across backbones, adapted tasks and diagnosed cases, with an analysis of remaining stage-specific bottlenecks.
\section{Related Work}
\textbf{Compositional visual reasoning and binding.} CLEVR and GQA evaluate reasoning with structured questions \cite{ref13,ref17}; GQA-Sub explicitly examines reasoning consistency across subquestions \cite{ref16}. Winoground, ARO, and compositional grounding evaluate sensitivity to object--attribute and relational associations \cite{ref35,ref41,ref42}. Binding studies and work on correct perception with incorrect answers reveal that recognizing the constituents of a scene does not ensure their correct combination \cite{ref5,ref14,ref25}. Prerequisite-conditioned evaluation has also been studied in language and visual reasoning \cite{ref22,ref31,ref40}. SCoDA \cite{ref47} separates the cost of joint image--caption matching from the load imposed by different primitive types. InstaBind-Lite \cite{ref48} identifies wrong-instance attribute transfers among nearby same-class objects, and Song et al. \cite{ref50} trace location information and query-role representations in relative-position judgments. Concurrent work on SpaReCo-Bench \cite{ref56} similarly identifies inconsistent joint spatial judgments despite correct individual judgments. Our prerequisite-conditioned question answering examines how spatial roles and attributes are combined. The sufficient-facts intervention further tests whether retaining the original, consistent image disrupts the use of explicitly supplied evidence.

\textbf{Visual interference and evidence utilization.} Image--text conflict studies examine modality preferences when the inputs disagree \cite{ref10,ref29}. Visual distractors and retrieval-augmented contexts can also reduce reasoning accuracy, including when retrieved text is accurate \cite{ref2,ref45}. Internal spatial encodings have a prompt- and layer-dependent influence on answers \cite{ref36}; the Visual Insensitivity Gap \cite{ref49} further shows that changes detectable by a vision encoder may barely affect the output. Huynh et al. \cite{ref51} trace interference from additional irrelevant images through text representations, while Lyu et al. \cite{ref52} examine failures to correct false intermediate claims against visual evidence. We instead hold correct, sufficient textual facts fixed and add the consistent original image, testing interference without introducing either an unrelated image or a conflicting claim.

\textbf{Modular visual reasoning.} VisProg and ViperGPT use programs to compose visual operations; V* performs guided visual search \cite{ref12,ref34,ref37}. CCoT supplies scene graphs, SoM marks image regions, and Perception Tokens and SpatialVLM improve access to perceptual or spatial structure \cite{ref3,ref7,ref27,ref38}. REGROUND uses relation-guided attention \cite{ref4}. SpatiaLQA organizes task-relevant evidence through recursive scene graphs \cite{ref57}, while Perception Programs supplies structured tool outputs alongside images and questions \cite{ref54}. SeeingEye transfers visual observations to a text-only reasoner \cite{ref58}, while VISTA decouples perception from high-level reasoning through a controlled information bottleneck \cite{ref59}. Vision-as-a-Tool lets coding agents consult an external vision model on demand \cite{ref55}. These methods provide different ways to access, organize, or deliver visual information. Our diagnostics motivate a design criterion for such systems: distinguish the context needed to acquire facts from the evidence needed to use them for a particular target. Our sufficient-facts intervention directly tests the effect of retaining the source image once the facts are available. Object-Centric Repair instantiates this criterion, and comparisons with alternative evidence paths and paired evaluations of diagnosed cases test its utility.
\section{Diagnosing the Visual Composition Gap}
\begin{table}[!t]\centering\caption{\textbf{Conditional composition failure.} The three-probe condition requires both colors and the relation; the four-probe condition additionally requires target identity. SideBind-336 uses three probes; qualification is protocol- and model-specific. Joint answers require both object and color to be correct (Appendix B). GQA-Sub uses semantic scoring and requires all base answers to be correct.}\label{tab:1}
\begingroup
\small\setlength{\tabcolsep}{4pt}\renewcommand{\arraystretch}{1.13}
\adjustbox{max width=\linewidth}{\begin{tabular*}{\linewidth}{@{\extracolsep{\fill}}lrr@{}}\toprule
Model and population & Failure count & Rate (\%)\\
\midrule
\multicolumn{3}{l}{\textit{SideBind (1,160 questions)}}\\
Qwen3.5-4B, three probes & 212/657 & 32.27\\
Qwen3.5-4B, four probes & 133/483 & 27.54\\
\multicolumn{3}{l}{\textit{SideBind-336: color-only}}\\
DeepSeek-V4.1-Flash (Between) & 46/166 & 27.71\\
DeepSeek-V4.1-Flash (Of) & 33/165 & 20.00\\
GPT-6.1 Sol (Between) & 52/143 & 36.36\\
\multicolumn{3}{l}{\textit{SideBind-336: joint object and color}}\\
DeepSeek-V4.1-Flash & 18/165 & 10.91\\
GPT-6.1 Sol & 29/143 & 20.28\\
\multicolumn{3}{l}{\textit{GQA-Sub standalone (258 chains)}}\\
DeepSeek-V4.1-Flash & 11/94 & 11.70\\
GPT-6.1 Sol & 14/53 & 26.42\\
\bottomrule\end{tabular*}}\endgroup
\end{table}

\subsection{Conditioning on atomic correctness}
SideBind uses natural multi-object scenes and object annotations from Visual Genome, with color labels from VAW \cite{ref20,ref30}. To control the dependencies required by a question, we select two named referents, A and B, while retaining the entire original scene, including surrounding objects and context. When an additional attribute is needed to distinguish referents, we use the uniform \emph{object with attribute} template, excluding color and horizontal answer cues. Two identity-to-color questions (I2C) ask for their colors, PAIR REL asks for the relative horizontal position, REL2I asks which object occupies the requested side, and REL2C asks for its color. Thus the composition requires a spatial-role–object–attribute association with identifiable prerequisites, despite the visual complexity of the scene. All queries use independent calls on the same unmodified image.

We choose objects with distinct annotated colors so that returning the other object’s attribute is distinguishable from returning the target attribute. Spatial separation and low box overlap reduce ambiguity in the annotated relation. Automatic constraints and manual screening yield 1,160 composition questions from 753 families and 576 images. Questions and gold labels are preserved. Appendix A describes construction and scoring.

For family $f$, let $a_{f,A}$ and $a_{f,B}$ indicate correct color probes and $r_f$ indicate a correct pair-relation probe. Let $C_{f,s}$ indicate correct composition for side $s$. We define the prerequisite-conditioned failure rate (PCFR) as
\begin{equation}R_f=a_{f,A}a_{f,B}r_f,\quad \mathrm{PCFR}=\frac{\sum_{f,s}R_f(1-C_{f,s})}{\sum_{f,s}R_f}.\end{equation}
The sums run over retained family--side pairs. Requiring both color probes to pass allows us to test composition when the target and competing attributes are both independently reportable. A stricter qualification additionally requires the side-specific REL2I answer to be correct. This tests whether the gap remains when the model can also identify the target in a separate call. Both qualifications describe evidence elicited in independent calls.
\subsection{Correct probes leave a substantial gap}
Table~\ref{tab:1} reveals a substantial gap between reportable facts and their successful composition: Qwen3.5-4B fails on nearly a third of questions whose three prerequisite probes are correct. Even when target identity is also correctly reported, more than a quarter of the qualified questions fail. This persistence motivates examining how a model associates an identified target with its attribute, beyond whether it can report either separately. Among the 212 three-probe-qualified failures, 119 return the other object's color.

DeepSeek-V4.1-Flash \cite{ref64} and GPT-6.1 Sol \cite{ref65} exhibit the same type of qualified color-only failures on the separate SideBind-336 cohort (Table~\ref{tab:1}). Spatial wording may contribute to these failures. Motivated by COMFORT's findings on spatial expressions and reference frames \cite{ref43}, we replace \textit{Between A and B} with \textit{Of A and B} in the target-identity and composition questions, retaining the original answer formats. On the same 336 cases, DeepSeek's audited three-probe PCFR decreases to 20.00\%, leaving a substantial gap under the revised wording (Table~\ref{tab:1}). Joint object-and-color responses also leave a conditional gap; the protocols have distinct answer and qualification requirements (Appendix B). These results motivate examining target identification and attribute reporting together in Sec. 4.2.
\subsection{Beyond SideBind}
The controlled two-referent design makes the failure traceable in SideBind. We now ask whether the diagnosis extends to compositions involving a chain of intermediate objects and relations. Consider three questions in GQA-Sub: \textit{What kind of animal is black?} \textit{What is the cat on?} \textit{What is the laptop on?} The corresponding standalone question asks, \textit{What is beneath the laptop that the black cat is on?} The model has to identify the laptop through the cat before answering. We construct 258 answer-relay chains from existing GQA-Sub and balanced GQA questions \cite{ref16,ref13}, first evaluating each original step with preceding gold answers supplied as context. We then ask a single rewritten composition question requiring the model to resolve the intermediate referents and relations without those preceding answers.

The standalone questions recursively embed intermediate object descriptions in a single question, making the referents explicit without supplying the preceding answers as separate facts. We refine the wording of 21 generated questions to remove awkward or ambiguous relation expressions while preserving their chains and answers (Appendix A).

Both DeepSeek and GPT exhibit composition failures even on chains with every original base question answered correctly (Table~\ref{tab:1}). This extends the diagnosis beyond SideBind's fixed two-object color mapping. Both tasks establish a gap between facts that can be reported and their composition, but the required facts may not have been retrieved during the composition call itself. To distinguish this possibility from unreliable use of available evidence, we next supply the required facts directly.
\section{Visual Context Interferes with Evidence Use}
\begin{figure}[!t]\centering\includegraphics[width=\linewidth]{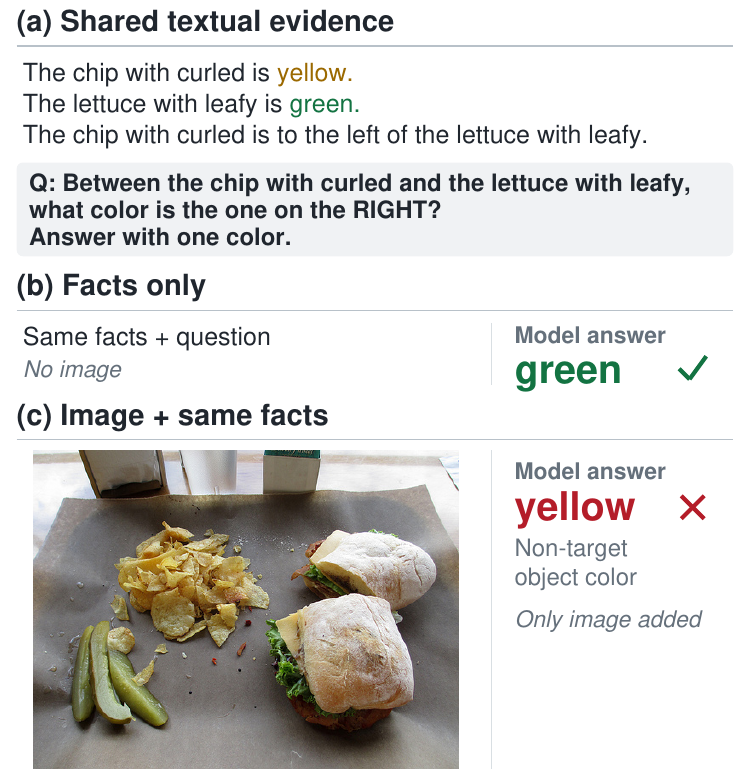}\caption{\textbf{The original image changes a correct answer.} The text establishes that the lettuce is on the right and is green. Adding the unmodified image, with the text held fixed, makes Qwen3.5-4B answer yellow, the chip's color. The prompt retains the \emph{object with attribute} template (Sec.~3.1).}\label{fig:2}\end{figure}
\begin{table}[!t]\centering\caption{\textbf{Accuracy (\%) with identical sufficient facts, with and without the image.} $\Delta$ denotes percentage-point change. LLaVA uses the A-left subset; DeepSeek's SideBind rows use audited scores.}\label{tab:2}
\begingroup
\small\setlength{\tabcolsep}{4pt}\renewcommand{\arraystretch}{1.13}
\adjustbox{max width=\linewidth}{\begin{tabular}{@{}lrrrr@{}}\toprule
Model & $N$ & Facts-only & Image + Facts & $\Delta$\\
\midrule
\multicolumn{5}{l}{\textit{SideBind: original (Between)}}\\
Qwen3.5-4B & 336 & 96.43 & 71.13 & -25.30\\
Qwen3.5-9B & 336 & 92.26 & 65.48 & -26.79\\
LLaVA-NeXT-7B & 172 & 92.44 & 75.58 & -16.86\\
DeepSeek-V4.1-Flash & 336 & 94.35 & 91.37 & -2.98\\
GPT-6.1 Sol & 336 & 100.00 & 98.21 & -1.79\\
\multicolumn{5}{l}{\textit{SideBind: revised (Of)}}\\
DeepSeek-V4.1-Flash & 336 & 97.32 & 94.35 & -2.98\\
\multicolumn{5}{l}{\textit{GQA-Sub}}\\
DeepSeek-V4.1-Flash & 258 & 98.45 & 89.92 & -8.53\\
GPT-6.1 Sol & 258 & 98.84 & 98.45 & -0.39\\
\bottomrule\end{tabular}}\endgroup
\end{table}

\subsection{Visual interference despite sufficient facts}
One explanation of the conditional gap is that the composition prompt fails to elicit facts that are readily accessible under simpler prompts. To test whether failures can occur even when visual retrieval is unnecessary, we provide the two annotated colors and their spatial relation as text. These facts are consistent with the image and sufficient to determine the answer. Facts-only receives this text and the original question, while Image + Facts receives the identical text and original unmodified image. Generation settings are fixed within each model. We call a case visual interference when the facts-only answer is correct and adding the image changes it to an error. Figure~\ref{fig:2} illustrates this transition: the model reports the competing object's true color instead of the target color.

The high facts-only accuracy in Table~\ref{tab:2} shows that the underlying composition is usually tractable when the necessary facts are supplied. Yet adding a consistent image substantially reduces accuracy for the three open-weight models on SideBind. For Qwen3.5-4B, 91 correct answers become incorrect and six incorrect answers become correct, yielding a net decline of 25.30 percentage points. The effect persists in the larger Qwen3.5 backbone, suggesting that scaling alone may not resolve this difficulty. By contrast, the two API models are comparatively stable when supplied with facts, despite substantial conditional failures in Sec. 3.2. This contrast distinguishes direct visual composition from reasoning over explicitly provided evidence. Unlike interference from added distractor images \cite{ref51}, the visual input here is the very scene from which the correct facts originate.

We repeat the sufficient-facts intervention on the same 336 cases with DeepSeek using the \textit{Of} wording introduced in Sec.~3.2. Both audited accuracies improve, yet the net decline remains 2.98 percentage points (Table~\ref{tab:2}). Neither decline reaches statistical significance under the exact paired test, but image-induced errors remain observable with the revised wording (Appendix B).

For GQA-Sub, we supply the original reference answers as text before the standalone question. The comparison extends the observation beyond SideBind: DeepSeek shows a clear decline, while GPT remains relatively stable. Together, these results suggest that the reliability of evidence use depends on both the model and the task. We next examine which answers change under the image intervention. Full paired statistics and subset details appear in Appendix B.
\subsection{Error structure and non-target evidence}
The content of the errors reveals more than the accuracy drop alone. For Qwen3.5-4B, nearly four fifths of the visual-interference errors (72/91) return the true color of the non-target object. The model reports a valid scene fact that answers a different question. This error pattern motivates explicit target association in the evidence path.

The four-probe result in Sec. 3.2 motivates testing whether an explicit target name within the answer is sufficient. In a separate image-only experiment with joint object-and-color responses, both DeepSeek and GPT sometimes name the correct object but supply the wrong color (Appendix B, Table~\ref{tab:7}). Thus a correctly reported target can coexist with an incorrect attribute. An intervention should address both target resolution and the evidence associated with that target.
\subsection{Evidence use is sensitive to presentation}
The presentation of competing evidence may matter even when the required facts and answer remain unchanged. We test this by reversing the two color statements, restating the spatial relation in the opposite direction, and swapping entity order in the question. The image and semantic task remain fixed. The 200-case paired cohort contains all 91 original interference cases and 109 originally both-correct controls.

Reversal raises image-plus-facts accuracy from 54.5\% to 79.0\% in the selected cohort, while facts-only accuracy remains high. Yet the change is bidirectional: some original errors recover and some originally correct answers become wrong. Among newly induced interference errors, the newly first-mentioned color predominates. Semantically equivalent presentations thus change which attribute is reported. The joint rewrite tests presentation sensitivity; paired outcomes and statistics are provided in Appendix B.

Together, these experiments identify target-specific evidence use as a design concern: sufficient facts can be disrupted by additional visual context, and a competing attribute can enter the answer even when the task is unchanged. This motivates an evidence path that explicitly associates facts with the target and limits their subsequent delivery. Appendix C reports a paired residual intervention on 50 of the 72 non-target color errors from Sec.~4.2.
\begin{figure*}[!t]\centering\includegraphics[width=\linewidth]{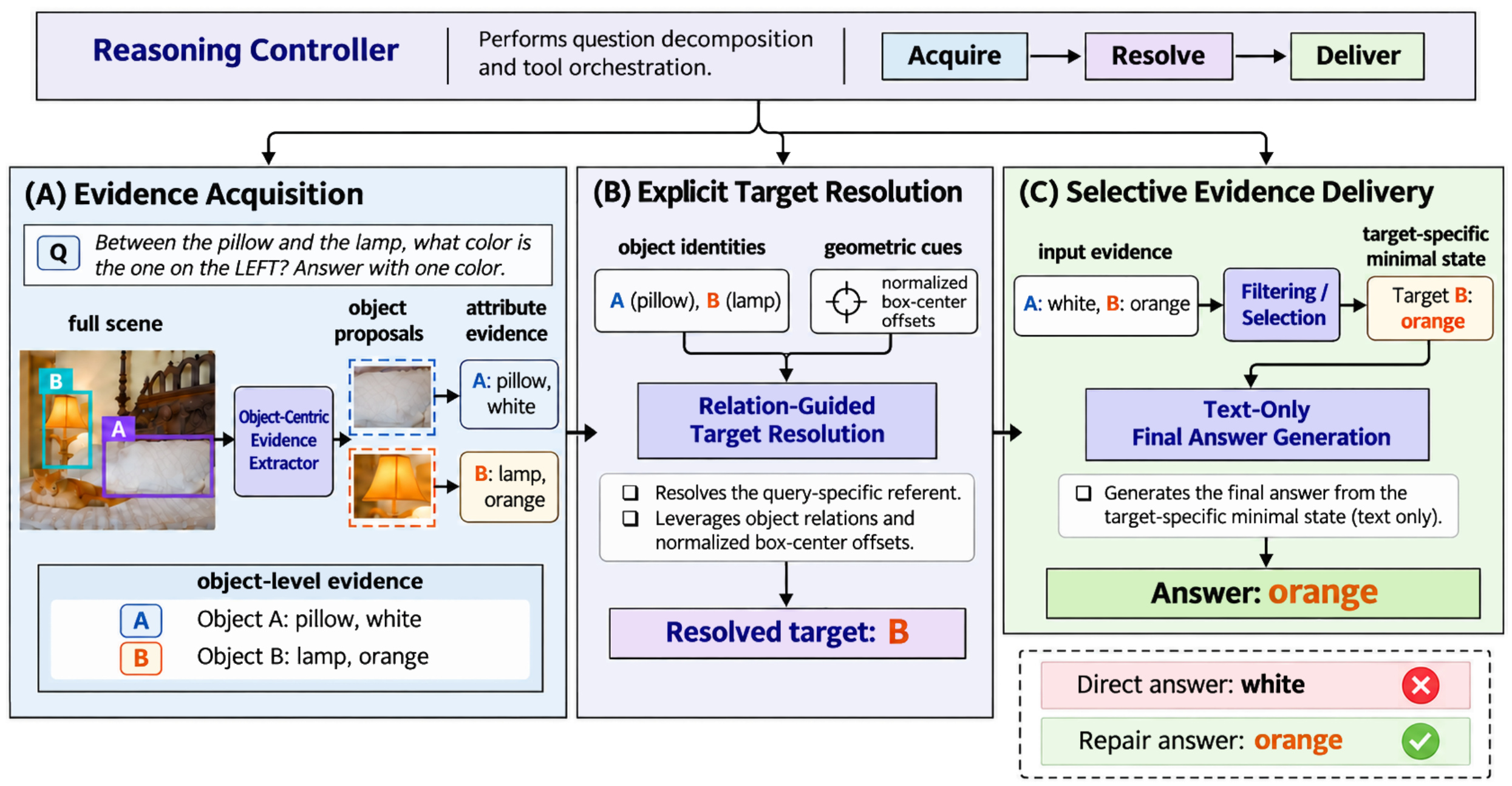}\caption{\textbf{Object-Centric Repair.} The workflow acquires the colors of the pillow and lamp separately, selects the lamp by comparing their locations, and delivers only its resolved state to the image-free answer call. The Reasoning Controller orchestrates acquisition, resolution, and delivery. Backbone accuracy uses fixed scheduling; controller evaluation replays recorded tool outputs.}\label{fig:3}\end{figure*}
\section{Diagnosis-Driven Evidence-Path Design}
\subsection{From diagnosis to design}
Our diagnostics motivate three design requirements. The composition gap (Sec. 3) suggests separating fact acquisition from combination. Non-target errors and joint responses (Sec. 4.2) motivate explicit target association. Sufficient-facts and presentation interventions (Secs. 4.1 and 4.3) motivate controlling evidence delivery after resolution. The resulting principle is to acquire with context, resolve explicitly, and deliver selectively. Complementarily, Layered-VQA \cite{ref53} shows the cost of fragmenting scenes even with supporting layers retained, highlighting the value of context during acquisition. Object-Centric Repair instantiates our principle as a training-free diagnostic intervention, testing whether a redesigned evidence path alleviates identified failures. Its shared workflow separates control and visual execution for cross-backbone evaluation.
\subsection{Question decomposition and workflow control}
A spatial composition question specifies relevant objects, a spatial relation and the attribute to report. We decompose it into grounding and selection of the referents, independent attribute reading, spatial-role resolution, target-state construction and answer generation. Rather than requiring every visual backbone to manage this sequence of tool calls, we separate workflow control from perception. DeepSeek-V4.1-Flash serves as a reasoning controller, realizing the decomposition through an ordered sequence of nine tool calls (Fig.~\ref{fig:3}).

The two implementations share the same prescribed operations. With recorded tool outputs, DeepSeek reproduces the call sequence and target state on all 1,734 replay questions (Table~\ref{tab:19}). Fixed scheduling executes the corresponding visual operations for each VLM. We thus assess orchestration consistency and visual composition accuracy independently under a common evidence-processing design (Appendix E).
\subsection{Object-centric evidence acquisition}
A full scene description is unnecessary when the relevant referents are specified by the question. We acquire facts separately for those referents. For image $I$ and referent $u\in\{A,B\}$, MM-GDINO-L supplies candidate regions $B_u=D(I,u)$ \cite{ref24,ref28,ref46}, without the target color or requested side. If several candidates exist, the target VLM selects one from a numbered crop grid; a singleton is retained directly. The same VLM then reads each selected rectangular crop:
\begin{equation}\hat c_u=V_{\mathrm{color}}(\mathrm{crop}(I,\hat b_u)),\quad u\in\{A,B\}.\end{equation}
This restricts attribute acquisition to a specified object rather than asking the model to read and associate several attributes from the full scene in one operation. The detector supplies localization candidates, while the VLM selects the region and recognizes its attribute. No additional training is performed. Appendix E gives candidate thresholds, fallback and prompts.
\subsection{Explicit target resolution}
Acquiring the two colors is insufficient until their roles in the question are resolved. Let $(x_u,y_u)$ be the center of selected box $\hat b_u$. For horizontal or vertical questions, the program computes $d_x=(x_A-x_B)/W$ or $d_y=(y_A-y_B)/H$, with image dimensions $W,H$. The coordinate axes increase to the right and downward, respectively. A negative difference places A left of or above B, and a positive one places A right of or below B, on the requested axis. A near tie (normalized tolerance of $10^{-9}$) or invalid geometry yields an unknown target. Otherwise, the requested side selects the target, separating spatial resolution from attribute readout.
\subsection{Minimal evidence delivery}
After the target is resolved, the answer no longer requires both objects' attributes or the complete image. We serialize only the selected object and its read attribute:
\begin{equation}S_q=(\hat t,\hat c_{\hat t}),\qquad \hat y=V_{\mathrm{text}}(q,S_q).\end{equation}
The final call receives the original question $q$ and this state, with unavailable information serialized as unknown. The competing attribute and original image are excluded. Unlike a decomposition that returns to the full image for the final answer, this interface limits the evidence available at that stage. The composition is largely completed upstream; the final VLM call chiefly reads out and formats its result. Figure~\ref{fig:3} shows a recorded example. We evaluate the complete route and compare alternative evidence paths to examine the value of different ways of organizing evidence.
\section{Experimental Evaluation}
\begin{table}[!t]\centering\caption{\textbf{SideBind color accuracy (\%) and Repair gain over Direct (pp).} Each backbone answers 1,160 questions. Intervals are 95\% family-bootstrap intervals; the best accuracy per row is bold.}\label{tab:3}
\begingroup
\small\setlength{\tabcolsep}{4pt}\renewcommand{\arraystretch}{1.13}
\adjustbox{max width=\linewidth}{\begin{tabular}{@{}lrrrr@{}}\toprule
Backbone & Direct & \shortstack{Repair +\\SAM3} & Repair & Gain [95\% CI]\\
\midrule
Qwen3.5-4B & 62.59 & 75.78 & \textbf{77.33} & +14.74 [11.36,18.23]\\
Qwen3.5-9B & 67.33 & 76.98 & \textbf{78.36} & +11.03 [7.82,14.27]\\
Qwen3-VL-4B & 66.12 & 73.19 & \textbf{73.97} & +7.84 [4.43,11.27]\\
Qwen3-VL-8B & 66.38 & \textbf{77.59} & 76.98 & +10.60 [7.06,14.15]\\
InternVL3.5-8B & 65.43 & 68.62 & \textbf{69.66} & +4.22 [0.77,7.78]\\
LLaVA-NeXT-7B & 56.81 & 62.41 & \textbf{64.48} & +7.67 [4.08,11.16]\\
\bottomrule\end{tabular}}\endgroup
\end{table}

\subsection{SideBind across backbones}
We first ask whether the explicit route is useful beyond the model that motivated it. We evaluate Qwen3.5-4B and 9B \cite{ref60}, Qwen3-VL-4B and 8B \cite{ref61}, InternVL3.5-8B \cite{ref62}, and LLaVA-NeXT-7B \cite{ref63}. Each of the six backbones answers the same SideBind questions with Direct, Repair and Repair + SAM3 \cite{ref6}, which adds mask isolation before attribute reading. Direct uses the original image and question; Repair executes the shared workflow with fixed scheduling. Table~\ref{tab:3} reports accuracy and paired family-bootstrap gain intervals.

Repair improves all six backbones by 4.22--14.74 percentage points, with positive paired gain intervals (Table~\ref{tab:3}). The consistent direction across model families and sizes supports the utility of the design under different visual execution capabilities. We examine the effect of mask isolation in Sec. 6.3; Appendix D details scoring and paired gains (Table~\ref{tab:13}).

\begin{table*}[!t]\centering\caption{\textbf{External joint object-and-color accuracy (\%).} All backbones answer 1,148 adapted questions. $\Delta$ is Repair minus Direct in percentage points. Model-specific evaluation details are provided in Appendix D.}\label{tab:4}
\begingroup
\small\setlength{\tabcolsep}{4pt}\renewcommand{\arraystretch}{1.13}
\adjustbox{max width=\linewidth}{\begin{tabular*}{\linewidth}{@{\extracolsep{\fill}}lrrrrr@{}}\toprule
Backbone & Direct & CCoT & SoM-ad. & Repair & $\Delta$\\
\midrule
Qwen3.5-4B & 45.03 & 42.07 & 41.90 & \textbf{51.48} & +6.45\\
Qwen3.5-9B & \textbf{50.52} & 44.77 & 34.41 & \textbf{50.52} & 0.00\\
Qwen3-VL-4B & 43.38 & 41.46 & 42.94 & \textbf{53.05} & +9.67\\
Qwen3-VL-8B & 41.90 & 44.08 & 41.55 & \textbf{50.26} & +8.36\\
InternVL3.5-8B & 38.24 & 40.42 & 42.77 & \textbf{43.73} & +5.49\\
LLaVA-NeXT-7B & 19.34 & 29.09 & 7.84 & \textbf{31.53} & +12.20\\
\bottomrule\end{tabular*}}\endgroup
\end{table*}

\begin{table*}[!t]\centering\refstepcounter{table}\label{tab:5}
\begin{minipage}[t]{0.48\textwidth}\caption*{\textbf{Table 5a. Alternative interventions.} Qwen3.5-4B on SideBind. Gain and rescue/loss (R/L) are relative to Direct.}
\begingroup
\small\setlength{\tabcolsep}{4pt}\renewcommand{\arraystretch}{1.13}
\adjustbox{max width=\linewidth}{\begin{tabular*}{\linewidth}{@{\extracolsep{\fill}}lrrr@{}}\toprule
Interface & Acc. & Gain [95\% CI] & R/L\\
\midrule
Direct & 62.59 & -- & --\\
Decompose-only & 61.29 & -1.29 [-4.57, 1.99] & 194/209\\
Defocus & 64.48 & +1.90 [-0.43, 4.23] & 107/85\\
Repair + SAM3 & 75.78 & +13.19 [9.74, 16.68] & 294/141\\
Repair & \textbf{77.33} & +14.74 [11.36, 18.23] & 295/124\\
\bottomrule\end{tabular*}}\endgroup\end{minipage}\hfill
\begin{minipage}[t]{0.48\textwidth}\caption*{\textbf{Table 5b. Recovery of diagnosed Direct failures.} Qwen3.5-4B on SideBind.}
\begingroup
\small\setlength{\tabcolsep}{4pt}\renewcommand{\arraystretch}{1.13}
\adjustbox{max width=\linewidth}{\begin{tabular}{@{}lrrr@{}}\toprule
Diagnostic group & Rescued & Rate (\%) & 95\% CI (\%)\\
\midrule
\shortstack[l]{Composition gap\\\textit{Three probes correct}} & 159/212 & 75.0 & [68.9, 80.8]\\
\shortstack[l]{Non-target evidence\\\textit{Three probes correct; other color}} & 94/119 & 79.0 & [71.2, 86.0]\\
\shortstack[l]{Visual interference\\\textit{Matched Direct failures}} & 22/31 & 71.0 & [54.8, 87.1]\\
All Direct errors & 295/434 & 68.0 & [63.4, 72.4]\\
\bottomrule\end{tabular}}\endgroup\par\smallskip{\footnotesize Groups may overlap. Intervals are 95\% family-bootstrap CIs. Of 726 Direct successes, 124 regress (17.1\%). Full paired statistics are in Appendix D.}\end{minipage}
\end{table*}

\subsection{Does Repair address the diagnosed failures?}
Beyond aggregate gains, the critical test is whether the evidence-path design alleviates the failures that motivated it. We link the prerequisite and sufficient-facts diagnostics to paired Direct and Repair answers. Repair recovers most errors in all three diagnostic groups (Table~\ref{tab:5}b), connecting the gains to the diagnosed behaviors. Among the 657 questions with all three probes correct, Repair rescues 159 of the 212 Direct failures, including 94 of the 119 answers that return the other object's color. It also loses 82 of 445 Direct successes, yielding a net accuracy increase from 67.7\% to 79.5\% on this same qualified population. Under the four-probe criterion, Repair rescues 101 errors and loses 68 correct answers (Table~\ref{tab:17}).

In the separately screened interference cohort, 56 of the 91 cases match the Repair evaluation; 31 also fail under Direct, of which Repair rescues 22. The other 25 were correct under Direct, illustrating that the paired interference and Direct diagnostics are complementary rather than interchangeable. Repair also corrects 136 of 222 Direct errors when at least one of the three probes fails (Table~\ref{tab:17}).

\subsection{Ablation and alternative evidence paths}
We next examine whether simpler changes to the evidence path suffice. Decompose-only asks for the identity before querying color from the full image. Defocus suppresses content outside the predicted object regions. Both address parts of the diagnosis, but neither delivers only the resolved target attribute. Paired gain intervals include zero (Table~\ref{tab:5}a). Decompose-only changes many decisions in both directions, consistent with the joint-answer and presentation experiments: a different way of querying evidence can change answers without consistently improving composition.

Repair + SAM3 preserves the explicit target-state interface and additionally isolates the object with a segmentation mask inside the selected box, with a box fallback. Both variants improve over Direct, but box-only Repair has the higher point estimate on five backbones. Qwen3.5-4B favors boxes by 1.55 points (95\% interval [0.18, 2.92]), whereas Qwen3-VL-8B favors masks. More precise isolation is thus not consistently beneficial. The mask comparison isolates the crop-input change; the full Repair intervention jointly changes acquisition, resolution and delivery.
\subsection{Adapted external tasks}
Whereas GQA-Sub tests the reach of our behavioral diagnosis across question-chain structures, the external evaluation tests the transfer of the resulting evidence-path design. We adapt PACO \cite{ref32} and official MultihopSpatial test images \cite{ref21} to joint object-and-color questions in four image-plane directions: left, right, above and below. The 1,148 questions from 391 images are balanced across directions, expanding SideBind's sources, roles and answer format. MultihopSpatial images are matched to PACO annotations.

We compare Direct, CCoT, SoM-adapt and Repair under the same questions and joint scorer. CCoT \cite{ref27} supplies a generated scene graph together with the image, whereas SoM-adapt \cite{ref38} marks frozen candidate regions. These methods organize or expose more visual evidence; Repair resolves the target before passing its state to the final call. This comparison tests the target-specific route against other structured inputs; Sec. 6.5 examines their downstream computation costs.

Repair achieves the highest or tied highest pooled accuracy on all six backbones (Table~\ref{tab:4}), improving over Direct on five and tying on Qwen3.5-9B. CCoT also benefits several backbones, illustrating the value of structured evidence. Gains vary between horizontal and vertical reasoning even under the same explicit procedure, drawing attention to the quality of upstream perceptual evidence. Appendix D reports results by axis and paired gains (Tables~\ref{tab:14} and~\ref{tab:15}).
\subsection{Remaining bottlenecks and computational cost}
On the horizontal external subset, attribute reading is the largest first-failure category for each backbone (41.9\% overall; Table~\ref{tab:16}). We separately trace regressions, where Direct is correct but Repair fails. Target selection, grounding and attribute reading account for 99.7\% of SideBind regressions and 84.3\% of external regressions (Table~\ref{tab:21}).

Final-only regressions are more prominent on external joint tasks. For Qwen3.5-4B, all 12 name the competing object despite a sufficient target state; ten preserve the correct color. Joint scoring exposes an error that color-only scoring would miss. Explicit states make these errors traceable, highlighting reliable perception and faithful state readout as priorities.

Downstream Repair costs more than Direct but less than CCoT on the horizontal subset. Tables~\ref{tab:18} and~\ref{tab:20} separate these costs from shared detection and controller replay.
\section{Discussion and Conclusion}
Our results distinguish access to visual facts from their use in composition. SideBind makes this distinction observable within natural scenes, while the sufficient-facts intervention allows us to examine evidence use independently of the need to retrieve those facts. Object-Centric Repair translates this distinction into a design principle: the context needed to acquire evidence can differ from that needed to use it.

\textbf{Visual context as a stage-dependent resource.} Work on visual insensitivity \cite{ref49} and distraction \cite{ref51} points to complementary failures of evidence use. Layered-VQA \cite{ref53} highlights the cost of fragmenting visual evidence, while failures to verify intermediate claims against images \cite{ref52} illustrate the importance of retaining access to the scene. Together with our findings, these observations suggest that the question is not simply how much visual information a model should receive, but when and for what purpose it should receive it. Future systems could retain the full scene for discovering and checking facts, then construct a task-specific evidence state for each reasoning step, returning to the image when that state is incomplete or uncertain. This would allow visual context to be selected according to the evolving needs of a task rather than remain fixed throughout inference.

\textbf{Implications for visual tools and agents.} Systems that consult visual tools \cite{ref55,ref58} typically aim to improve access to relevant observations. Our results suggest a complementary design objective: preserving the association between a returned observation and its referent through subsequent reasoning. The final-stage substitutions in Sec. 6.5 show why even correct tool outputs may be insufficient. An agent could maintain explicit entity--attribute records, track their sources, and check that its generated answer or action is consistent with those records. Rather than forwarding every observation to every subsequent call, it could select evidence according to the current subgoal while retaining access to the original sources for verification. Such a design may be particularly useful in multi-step agent workflows, where an incorrectly associated fact can become the premise for later decisions.

\textbf{Evaluating composition beyond final answers.} Longer reasoning chains introduce further opportunities for evidence to be lost, reassigned or used out of context. The GQA-Sub results motivate extending controlled composition tests to richer image and video tasks, where objects must be tracked across relations, views or time. Benchmarks could annotate intermediate referents and evidence dependencies, measure whether each transition preserves the required associations, and vary the availability of irrelevant or competing evidence while keeping the task fixed. This would complement final-answer accuracy with a test of whether the model actually preserves the facts needed along the reasoning path. Explicit intermediate states also offer a potential basis for process supervision and targeted training.

\textbf{Limitations and future work.} We tested Repair on questions that identify an object by its position and ask for its color. Its effectiveness for other attributes and semantic relations remains open. Our experiments also leave the separate effects of the image and the competing attribute unresolved. Given the short chains in our main evaluation, we disabled thinking for DeepSeek and used GPT's lowest reasoning effort. Future work could vary reasoning budget, chain length and context length independently to test whether additional computation helps strong models maintain entity--attribute associations across steps.

In conclusion, reliable visual composition calls for both accurate perception and faithful use of the acquired evidence. Separating acquisition, target resolution and evidence delivery offers a way to diagnose failures and design systems that preserve the associations on which reasoning depends.
\section*{LLM Usage Statement}
OpenAI Codex assisted with statistical and plotting code, manuscript restructuring, English drafting, and Chinese translation. ChatGPT assisted with manuscript revision. DeepSeek-V4.1-Flash and GPT-6.1 Sol are evaluated in the reported diagnostics; DeepSeek also serves as the workflow controller in the tool-orchestration evaluation.
\clearpage
\onecolumn\appendix\section{Task Construction and Evaluation Protocol}
\textbf{SideBind construction.} We combine Visual Genome \cite{ref20} images and object annotations with VAW \cite{ref30} color labels. The source pool contains 1,996 composition questions. Automatic constraints require box area $\geq 0.02$ of the image, normalized horizontal center separation $\geq 0.2$, and pair IoU $\leq 0.1$. At most two families are drawn per image. Referents exclude color and horizontal answer cues. All questions in the source pool were manually inspected in an order determined by initial error frequency. Retention was based on object overlap, referent uniqueness, and spatial-relation validity. The 1,160 retained questions preserve their original images, questions and labels. Of 753 families, 407 retain both sides and 346 retain one. The separately screened facts cohort retains 336 of 500 test-image cases from distinct images and families (169 LEFT, 167 RIGHT). Figure~\ref{fig:2} shows the full photograph for image 2319718 (case \texttt{RB2\_FI500\_0416}).

\textbf{Questions and scoring.} I2C asks the referent color; PAIR REL asks whether A is left or right of B; REL2I asks for the referent on the requested side; REL2C asks its color. The palette is red, orange, yellow, green, blue, purple, pink, brown, black, white and gray. Evaluation checks explicit answers against the label vocabulary, recognizing case variants of valid color labels. Conservative initial-answer extraction and review of extraction errors support this protocol; invalid answers count as errors. Repair accepts parsed labels and the unknown fallback. For the main SideBind evaluation, open-weight backbones use greedy decoding without thinking, batch size one and a 16-token cap (32 for InternVL).

\textbf{Qualification.} Strict qualification requires a correct spatial relation and both colors (the three probes in Eq.~1). The four-probe criterion also requires the target identity. Path qualification requires the relation, target color and target identity, irrespective of the other object's color.

\textbf{GQA-derived chains.} For released GQA-Sub questions \cite{ref16}, we require exact image, question and answer matches against balanced GQA \cite{ref13}. We use native GQA programs to reassemble existing questions into answer-relay chains, rather than retaining an official subquestion order. Each step preserves its original wording; its input and output objects must resolve uniquely under scene-graph replay with all previous questions and gold answers supplied. Each successive input object matches the preceding output object. We exclude plural and collective cases, implicit pronouns, unsupported relations and missing attributes. Of 258 chains, 256 have three base questions and two have four. All-base-correct subsets consist of three-step chains. All 258 chains enter the facts intervention. Appendix B reports the scoring variants.

\textbf{Relay and standalone wording.} One relay chain first establishes that the small animal is a dog and then that the dog is sitting in a chair. The last native question asks, ``What is this chair in front of?'' The standalone form asks, ``In front of what is the chair that the small dog is sitting in?'' Both are scored against plant. This example retains the relation and its direction while making the referent explicit. Standalone questions are generated by recursively embedding intermediate object descriptions. Wording was manually refined in 21 generated questions without changing their chains or answers. Conditioned on the preceding base answers, the final relay step gives 94/155 for DeepSeek and 53/105 for GPT. Standalone composition qualifies on all original base questions, including the final relay step; the two conditional rates thus use different denominators.

A second example (104f5ddc22bb3ce58e12) asks: ``Which kind of animal is black?'', ``What is the cat on?'', and ``What is the laptop on?'' The standalone question is ``What is beneath the laptop that the black cat is on?'' It preserves the answer and replaces the generated wording ``What is the laptop that the black cat is on on?'' with a clearer relation expression. The nested description specifies the intermediate referent without providing the preceding gold context.

\section{Additional Behavioral Diagnostics}
\textbf{API protocols and prompt robustness.} DeepSeek-V4.1-Flash receives one user message per item, with no tools or system message, temperature zero, thinking disabled and a 512-token cap in the facts diagnostic. GPT-6.1 Sol uses the lowest advertised reasoning effort, fresh isolated threads and no tools. Original composition and local probes are independent calls. The separate image-only joint protocol uses ``Of A and B, which one is on the LEFT/RIGHT, and what color is it? Answer with the object and one color.'' It is distinct from the color-only \textit{Of} wording control below. DeepSeek gets the object right on 274/336, the color on 253/336 and both on 238/336; it fails on 18/165 three-probe-qualified and 8/124 four-probe-qualified examples. GPT evaluates its 143 color-only qualified cases, with object, color and joint correct counts of 120, 114 and 114, and 29/143 joint conditional failures. DeepSeek joint and original color-only qualification counts are 165 and 166. DeepSeek color scoring uses the color attributed to the named object, even if the object is wrong. GPT color scoring requires a correct color word and a creditable object/color assignment. Seven GPT answers containing the gold color alongside an incorrectly identified object fail that credit condition. Counting raw parsed color matches would yield 114, 6, 7 and 16 across the four cells. Table~\ref{tab:7} uses the model-specific scoring rules described above.

\textbf{Spatial wording control.} We rerun DeepSeek-V4.1-Flash on the frozen SideBind-336 cohort, replacing only \textit{Between} with \textit{Of} in REL2I and REL2C. Color and pair-relation probes and answer formats are unchanged. The revised composition prompt is ``Of A and B, what color is the one on the LEFT/RIGHT? Answer with one color.'' All 2,352 logical requests (seven per case) complete. The audited image-only composition score is 232/336, with 33/165 three-probe-qualified failures. The original and revised protocols qualify separately.

Table~\ref{tab:6} reports paired outcomes for both wording protocols, including strict scoring for the revised wording ($-3.57$ pp). Audited scoring credits explicit, valid final labels recovered from strictly invalid responses; near-color terms, ambiguous multi-color responses and incorrect answers receive no credit. Only DeepSeek was tested with the revised wording in the facts intervention. The joint object-and-color evaluation used images alone.

\begin{center}\begin{minipage}{\linewidth}\centering\captionof{table}{\textbf{Paired sufficient-facts results.} Losses and gains compare image-plus-facts with facts-only. Intervals for accuracy differences use image-cluster bootstrap and are in percentage points. Exact McNemar $p$ is unadjusted and treats QA pairs as independent, so the image-cluster interval is primary for GQA. Of (audit/strict) rows use revised SideBind wording; other SideBind rows use Between.}\label{tab:6}
\begingroup
\small\setlength{\tabcolsep}{4pt}\renewcommand{\arraystretch}{1.13}
\adjustbox{max width=\linewidth}{\begin{tabular}{@{}lrrrrrrrrrr@{}}\toprule
Cohort & Model & N & Facts & +Image & Both right & Loss & Gain & Both wrong & 95\% interval & $p$\\
\midrule
SideBind & Qwen3.5-4B & 336 & 324 & 239 & 233 & 91 & 6 & 6 & [-30.36, -20.24] & $1.33\times10^{-20}$\\
SideBind & Qwen3.5-9B & 336 & 310 & 220 & 208 & 102 & 12 & 14 & [-32.14, -21.43] & $6.01\times10^{-19}$\\
SideBind & LLaVA-NeXT-7B & 172 & 159 & 130 & 124 & 35 & 6 & 7 & [-23.84, -9.88] & $4.87\times10^{-6}$\\
SideBind & DeepSeek-V4.1-Flash & 336 & 317 & 307 & 290 & 27 & 17 & 2 & [-6.85, 0.89] & 0.174\\
SideBind & GPT-6.1 Sol & 336 & 336 & 330 & 330 & 6 & 0 & 0 & [-3.27, -0.60] & 0.031\\
\midrule
Of (audit) & DeepSeek-V4.1-Flash & 336 & 327 & 317 & 308 & 19 & 9 & 0 & [-5.95, 0.00] & 0.0872\\
Of (strict) & DeepSeek-V4.1-Flash & 336 & 305 & 293 & 267 & 38 & 26 & 5 & [-8.33, 0.89] & 0.1686\\
\midrule
GQA-Sub & DeepSeek-V4.1-Flash & 258 & 254 & 232 & 231 & 23 & 1 & 3 & [-14.44, -3.63] & $2.98\times10^{-6}$\\
GQA-Sub & GPT-6.1 Sol & 258 & 255 & 254 & 254 & 1 & 0 & 3 & [-1.26, 0.00] & 1.000\\
\bottomrule\end{tabular}}\endgroup
\end{minipage}\end{center}

\begin{center}\begin{minipage}{\linewidth}\centering\captionof{table}{\textbf{Joint object and color.} GPT evaluates 143 previously qualified cases.}\label{tab:7}
\begingroup
\small\setlength{\tabcolsep}{4pt}\renewcommand{\arraystretch}{1.13}
\adjustbox{max width=\linewidth}{\begin{tabular*}{\linewidth}{@{\extracolsep{\fill}}lrrrr@{}}\toprule
Model & Both right & Object only & Color only & Both wrong\\
\midrule
DeepSeek & 238 & 36 & 15 & 47\\
GPT & 114 & 6 & 0 & 23\\
\bottomrule\end{tabular*}}\endgroup
\end{minipage}\end{center}

\textbf{GQA-Sub scoring and paired results.} Table~\ref{tab:8} scores all native steps in gold relay context. Table~\ref{tab:9} distinguishes the two qualifications. The relay endpoint conditions on preceding steps; standalone correctness conditions on every native step, including the endpoint. Semantic scoring uses fixed lexical equivalences and strict scoring uses normalized exact match. Expanded scoring is available for DeepSeek only. GPT uses fresh threads at low reasoning effort. DeepSeek uses direct API calls at temperature zero, thinking disabled and a 512-token cap.

For the paired comparison, original full-answer sentences from all base steps precede the standalone question. The text is identical within each pair. Table~\ref{tab:10} quantifies paired changes using image clusters to account for repeated variants. On DeepSeek's 94 semantically qualified chains, facts alone yield 92/94 and adding the image yields 93/94.

\begin{center}\begin{minipage}{\linewidth}\centering\captionof{table}{\textbf{GQA-Sub native base questions.} Step 3 is the endpoint for three-question chains.}\label{tab:8}
\begingroup
\small\setlength{\tabcolsep}{4pt}\renewcommand{\arraystretch}{1.13}
\adjustbox{max width=\linewidth}{\begin{tabular*}{\linewidth}{@{\extracolsep{\fill}}lrrrrrr@{}}\toprule
Model & Scoring & All base items & Step 1 & Step 2 & Step 3 & Step 4\\
\midrule
DeepSeek & Semantic & 543/776 & 213/258 & 195/258 & 135/258 & 0/2\\
DeepSeek & Strict & 474/776 & 207/258 & 162/258 & 105/258 & 0/2\\
DeepSeek & Expanded & 573/776 & 223/258 & 211/258 & 139/258 & 0/2\\
GPT & Semantic & 464/776 & 200/258 & 142/258 & 120/258 & 2/2\\
GPT & Strict & 446/776 & 197/258 & 134/258 & 113/258 & 2/2\\
\bottomrule\end{tabular*}}\endgroup
\end{minipage}\end{center}

\begin{center}\begin{minipage}{\linewidth}\centering\captionof{table}{\textbf{GQA-Sub relay and rewritten standalone questions.} CI is the 95\% image-cluster interval of conditional standalone accuracy.}\label{tab:9}
\begingroup
\small\setlength{\tabcolsep}{4pt}\renewcommand{\arraystretch}{1.13}
\adjustbox{max width=\linewidth}{\begin{tabular*}{\linewidth}{@{\extracolsep{\fill}}lrrrrrrr@{}}\toprule
Model & Scoring & Relay & Qual. relay & Standalone & Qual. stand. & PCFR (\%) & CI (\%)\\
\midrule
DeepSeek & Semantic & 134/258 & 94/155 & 138/258 & 83/94 & 11.70 & [77.67, 96.23]\\
DeepSeek & Strict & 104/258 & 67/129 & 113/258 & 61/67 & 8.96 & [80.39, 98.57]\\
DeepSeek & Expanded & 138/258 & 107/180 & 142/258 & 95/107 & 11.21 & [79.17, 96.08]\\
GPT & Semantic & 122/258 & 53/105 & 103/258 & 39/53 & 26.42 & [59.57, 87.23]\\
GPT & Strict & 115/258 & 48/96 & 101/258 & 34/48 & 29.17 & [55.56, 85.49]\\
\bottomrule\end{tabular*}}\endgroup
\end{minipage}\end{center}

\begin{center}\begin{minipage}{\linewidth}\centering\captionof{table}{\textbf{GQA-Sub paired image intervention, $N=258$ per row.} Changes are given as 95\% image-cluster intervals in percentage points.}\label{tab:10}
\begingroup
\small\setlength{\tabcolsep}{4pt}\renewcommand{\arraystretch}{1.13}
\adjustbox{max width=\linewidth}{\begin{tabular*}{\linewidth}{@{\extracolsep{\fill}}lrrrrrrr@{}}\toprule
Model & Scoring & Facts & +Image & Loss & Gain & 95\% CI & Exact $p$\\
\midrule
DeepSeek & Semantic & 254 & 232 & 23 & 1 & [-14.44, -3.63] & $2.98\times10^{-6}$\\
DeepSeek & Strict & 251 & 231 & 24 & 4 & [-13.87, -2.41] & 0.00018\\
DeepSeek & Expanded & 257 & 240 & 17 & 0 & [-11.42, -2.63] & $1.53\times10^{-5}$\\
GPT & Semantic & 255 & 254 & 1 & 0 & [-1.26, 0.00] & 1\\
GPT & Strict & 252 & 251 & 1 & 0 & [-1.26, 0.00] & 1\\
\bottomrule\end{tabular*}}\endgroup
\end{minipage}\end{center}

\textbf{Paired uncertainty.} Table~\ref{tab:6} reports the four paired outcomes. Original-template SideBind changes are $-25.30$, $-26.79$, $-16.86$, $-2.98$ and $-1.79$ pp in table order. Bootstrap intervals use 10,000 image draws with replacement (seed 20261008; seed 20261111 for the revised Of template). The three open-model comparisons have $p<.001$. For the original-template comparisons, Holm-adjusted $p$ values for GPT and DeepSeek are .0625 and .174. LLaVA uses the A-left subset selected after examining order-dependent inference performance. Under strict GQA matching, DeepSeek changes from 251/258 to 231/258 (24 losses, four gains) and GPT from 252/258 to 251/258 (one loss, no gains).

\textbf{Presentation control.} The order experiment reverses color-fact order and relation phrasing and swaps the referents' order in the question. Table~\ref{tab:11} shows how the 91 original interference cases and 109 controls changed under reversal. The 15 new interference errors include 11 newly first-mentioned colors, one original first-mentioned color and three third colors. A separate cohort of 56 path-qualified cases includes 28 failures on the composition question. In this cohort, accuracy changes from 56/56 to 45/56 with the image, and from 55/56 to 40/56 under reversal.

\begin{center}\begin{minipage}{\linewidth}\centering\captionof{table}{\textbf{Paired outcomes after reversal by original group.}}\label{tab:11}
\begingroup
\small\setlength{\tabcolsep}{4pt}\renewcommand{\arraystretch}{1.13}
\adjustbox{max width=\linewidth}{\begin{tabular*}{\linewidth}{@{\extracolsep{\fill}}lrrrr@{}}\toprule
Original & Both right & Interf. & Image right & Both wrong\\
\midrule
Both right & 90 & 15 & 2 & 2\\
Interference & 65 & 24 & 1 & 1\\
\bottomrule\end{tabular*}}\endgroup
\end{minipage}\end{center}

Among the 91 original interference cases, 25 remain wrong under reversal: 13 return the original A color, eight the original B color, three a third color and one an invalid or ambiguous answer. All 21 answers that match either candidate color give the non-target color. Reversed prompts use the same BF16 checkpoint and greedy first-token scoring.

\textbf{Thinking-budget comparison.} Table~\ref{tab:12} compares four protocols on 100 families (200 composition questions). DeepSeek Direct uses \texttt{deepseek-v4-flash-vision-exp}; both thinking budgets use \texttt{deepseek-flash}. Increasing the budget from 4,096 to 8,192 reduces invalid and truncated responses. The qualifying sets differ across protocols.

\begin{center}\begin{minipage}{\linewidth}\centering\captionof{table}{\textbf{Thinking-budget comparison, 700 QA / 200 composition questions.} The final two columns report failures/qualified questions. Invalid and truncated counts concern composition only and can overlap.}\label{tab:12}
\begingroup
\small\setlength{\tabcolsep}{4pt}\renewcommand{\arraystretch}{1.13}
\adjustbox{max width=\linewidth}{\begin{tabular*}{\linewidth}{@{\extracolsep{\fill}}lrrrrrr@{}}\toprule
Protocol & I2C & Pair relation & Composition & Invalid / trunc. & Strict PCFR & Path PCFR\\
\midrule
Qwen3.5-4B Direct & 139/200 & 70/100 & 98/200 & 3 / 0 & 25/68 & 28/88\\
DeepSeek Direct & 126/200 & 58/100 & 73/200 & 6 / 0 & 19/42 & 20/48\\
DeepSeek thinking 4,096 & 129/200 & 66/100 & 66/200 & 80 / 61 & 30/68 & 28/69\\
DeepSeek thinking 8,192 & 134/200 & 73/100 & 73/200 & 47 / 27 & 33/74 & 34/88\\
\bottomrule\end{tabular*}}\endgroup
\end{minipage}\end{center}

\section{Paired Residual Intervention}
\textbf{Paired residual protocol.} Of the 72 Qwen3.5-4B interference errors that returned the non-target color (Sec.~4.2), we retain the first 50 in the selection order that reproduce both condition-specific colors under one-step decoding (100/100 case-condition pairs). Each direction uses 50 examples at 32 post-block sites, giving 3,200 directional patches. Injection occurs once during the first prefill at the last processed prompt token. Self-patches cover blocks 0, 16, 28 and 31 for all cases and all 32 blocks for two cases: 512 checks, with zero maximum absolute first-token logit difference. Figure~\ref{fig:4} uses the same 50 cases at every block.

At blocks 28--31, facts-to-image rescue is 41, 45, 48 and 50 of 50. Reverse corruption is 8, 9, 19 and 50 of 50. The terminal state can already carry the answer, so control at this site leaves the onset of interference unresolved.
\begin{center}\begin{minipage}{\linewidth}\centering\includegraphics[width=0.85\linewidth]{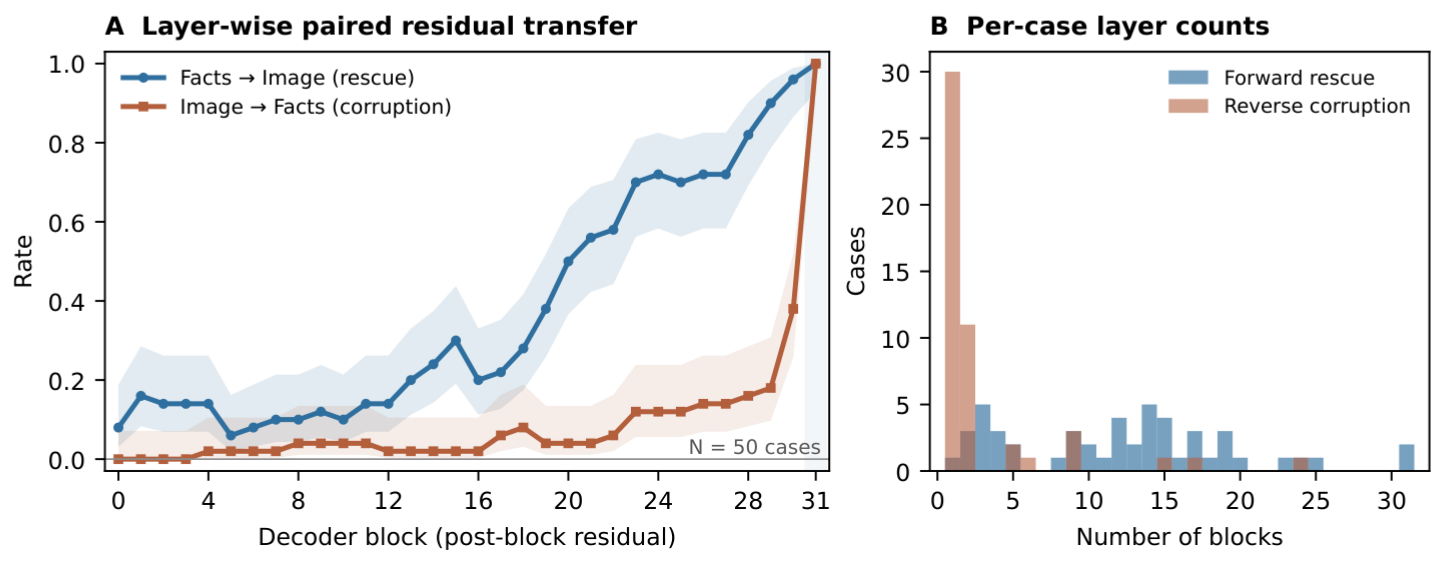}\captionof{figure}{\textbf{Bidirectional residual replacement.} Left: answer transfer at each of the 32 decoder blocks. Right: the distribution of the number of blocks that transfer the answer for each case.}\label{fig:4}\end{minipage}\end{center}

\section{Additional Repair Experiments}
\textbf{Oracle-region comparison.} On 200 questions, Direct answers 98 correctly. Oracle-region blur, decomposition, target-locked handoff and the full oracle procedure reach 119, 116, 122 and 124 correct, respectively. Full repair gains 13.0 percentage points [6.5, 19.5] by family bootstrap, rescues 25/28 path-qualified failures and preserves 77/98 Direct successes. Oracle variants use supplied localization.

\textbf{SideBind pairing and uncertainty.} The bootstrap resamples 753 families with replacement and keeps all retained QA sides in each sampled family. Gains use the ratio of summed score differences to summed QA counts. Intervals use the .025 and .975 quantiles over 10,000 draws at seed 20261008. The SideBind Qwen3.5-4B Wilson accuracy intervals for Direct, Decompose-only, Defocus, Repair + SAM3 and Repair are [59.76,65.33], [58.46,64.05], [61.69,67.18], [73.23,78.15] and [74.83,79.64]\%, respectively. The paired intervals characterize variation among the retained families.

\textbf{Answer evaluation.} Color answers are assessed against the same label vocabulary, including valid capitalization variants. The reported InternVL and LLaVA box-only Repair scores incorporate review of answer-extraction errors.

\textbf{External population and axes.} Joint object and dominant-color questions are formed from annotated pairs. Horizontal means left/right; Vertical means above/below in the image plane. Reference ordering and question membership are based on annotations and fixed before evaluation. Each axis has 574 questions from 287 families (287 questions per direction); 126 images are shared across axes. MultihopSpatial uses official test images with PACO matches for joint-task annotations. Repair resolves predicted boxes using the axis rule in Sec. 5.4. CCoT uses a 256-token scene-graph budget; final answers have a 256-token cap. SoM-adapt marks up to 32 deduplicated proposals. Tables~\ref{tab:14} and~\ref{tab:15} report per-axis and pooled results.

\begin{center}\begin{minipage}{\linewidth}\centering\captionof{table}{\textbf{SideBind counts and paired gains across backbones.} Every configuration has 1,160 questions. Intervals are 95\% family bootstrap in percentage points. Rescues and regressions compare bbox Repair with Direct.}\label{tab:13}
\begingroup
\small\setlength{\tabcolsep}{4pt}\renewcommand{\arraystretch}{1.13}
\adjustbox{max width=\linewidth}{\begin{tabular*}{\linewidth}{@{\extracolsep{\fill}}lrrrrrr@{}}\toprule
Backbone & Direct & Repair + SAM3 & Repair & SAM3 gain [95\% CI] & Repair gain [95\% CI] & Rescue/Loss\\
\midrule
Qwen3.5-4B & 726 & 879 & 897 & +13.19 [9.74, 16.68] & +14.74 [11.36, 18.23] & 295/124\\
Qwen3.5-9B & 781 & 893 & 909 & +9.66 [6.31, 12.95] & +11.03 [7.82, 14.27] & 253/125\\
Qwen3-VL-4B & 767 & 849 & 858 & +7.07 [3.45, 10.66] & +7.84 [4.43, 11.27] & 242/151\\
Qwen3-VL-8B & 770 & 900 & 893 & +11.21 [7.65, 14.78] & +10.60 [7.06, 14.15] & 268/145\\
InternVL3.5-8B & 759 & 796 & 808 & +3.19 [-0.42, 6.76] & +4.22 [0.77, 7.78] & 223/174\\
LLaVA-NeXT-7B & 659 & 724 & 748 & +5.60 [1.91, 9.25] & +7.67 [4.08, 11.16] & 266/177\\
\bottomrule\end{tabular*}}\endgroup
\end{minipage}\end{center}

\begin{center}\begin{minipage}{\linewidth}\centering\captionof{table}{\textbf{Adapted external task.} Correct joint answers out of 574 per axis: Horizontal (left/right); Vertical (above/below).}\label{tab:14}
\begingroup
\small\setlength{\tabcolsep}{4pt}\renewcommand{\arraystretch}{1.13}
\adjustbox{max width=\linewidth}{\begin{tabular*}{\linewidth}{@{\extracolsep{\fill}}lrrrrrrrr@{}}\toprule
Backbone & H Direct & H CCoT & H SoM-adapt & H Repair & V Direct & V CCoT & V SoM-adapt & V Repair\\
\midrule
Qwen3.5-4B & 220 & 200 & 247 & 253 & 297 & 283 & 234 & 338\\
Qwen3.5-9B & 245 & 216 & 161 & 236 & 335 & 298 & 234 & 344\\
Qwen3-VL-4B & 193 & 187 & 202 & 282 & 305 & 289 & 291 & 327\\
Qwen3-VL-8B & 190 & 205 & 204 & 245 & 291 & 301 & 273 & 332\\
InternVL3.5-8B & 192 & 194 & 202 & 190 & 247 & 270 & 289 & 312\\
LLaVA-NeXT-7B & 82 & 144 & 47 & 149 & 140 & 190 & 43 & 213\\
\bottomrule\end{tabular*}}\endgroup
\end{minipage}\end{center}

\begin{center}\begin{minipage}{\linewidth}\centering\captionof{table}{\textbf{Paired Repair gains on external tasks.} Gains over Direct are in percentage points on 1,148 questions, bootstrapped by image.}\label{tab:15}
\begingroup
\small\setlength{\tabcolsep}{4pt}\renewcommand{\arraystretch}{1.13}
\adjustbox{max width=\linewidth}{\begin{tabular*}{\linewidth}{@{\extracolsep{\fill}}lrrr@{}}\toprule
Backbone & Gain & 95\% CI & Rescue/Loss\\
\midrule
Qwen3.5-4B & 6.45 & [2.65, 10.20] & 223/149\\
Qwen3.5-9B & 0.00 & [-3.65, 3.61] & 180/180\\
Qwen3-VL-4B & 9.67 & [5.90, 13.52] & 245/134\\
Qwen3-VL-8B & 8.36 & [4.85, 11.85] & 239/143\\
InternVL3.5-8B & 5.49 & [1.91, 9.10] & 214/151\\
LLaVA-NeXT-7B & 12.20 & [8.73, 15.69] & 245/105\\
\bottomrule\end{tabular*}}\endgroup
\end{minipage}\end{center}

\textbf{Stage-error analysis.} On 574 horizontal questions per model, incorrect Repair answers are classified by first failing stage. Target selection compares the resolved role with the annotated target; grounding requires target-box IoU of at least 0.5; attribute scoring checks the read color. Invalid box-center geometry and wrong answers given sufficient state form separate categories. For InternVL3.5-8B, a separate horizontal run yielded 188 correct answers here, compared with 190 in Table~\ref{tab:14}. Correct final answers may contain compensating intermediate errors.

\textbf{External evaluation configuration.} Crop-color inputs use normalized labels. For InternVL3.5-8B, 455 text-only final calls (230 horizontal, 225 vertical) use Q4\_K\_M GGUF weights in llama.cpp and 693 use BF16. Upstream perception and the other methods retain their evaluation configurations.

\begin{center}\begin{minipage}{\linewidth}\centering\captionof{table}{\textbf{First failed Repair stage on 574 horizontal questions per model.} The InternVL row uses a separate horizontal run. Correct counts refer to final answers.}\label{tab:16}
\begingroup
\small\setlength{\tabcolsep}{4pt}\renewcommand{\arraystretch}{1.13}
\adjustbox{max width=\linewidth}{\begin{tabular*}{\linewidth}{@{\extracolsep{\fill}}lrrrrrr@{}}\toprule
Backbone & Target selection & Grounding & Attribute & Geometry & Final answer & Correct\\
\midrule
Qwen3.5-4B & 100 & 62 & 140 & 0 & 19 & 253\\
Qwen3.5-9B & 93 & 60 & 134 & 0 & 51 & 236\\
Qwen3-VL-4B & 94 & 64 & 134 & 0 & 0 & 282\\
Qwen3-VL-8B & 87 & 57 & 137 & 0 & 48 & 245\\
InternVL3.5-8B & 89 & 69 & 179 & 0 & 49 & 188\\
LLaVA-NeXT-7B & 93 & 84 & 152 & 0 & 96 & 149\\
Total & 556 & 396 & 876 & 0 & 263 & 1353\\
\bottomrule\end{tabular*}}\endgroup
\end{minipage}\end{center}

\textbf{Linking individual cases.} Exact question, family, image, referent and label identity match 219 of the 336 facts cases to the retained evaluation. The other 117 are outside the original repair source pool. Of the 91 visual-interference cases, 56 match, including 45 of the 72 other-object-color errors. Direct other-object-color errors and image-induced other-object-color errors are scored on their respective calls. Table~\ref{tab:17} reports the paired subsets and uncertainty; the comparisons do not adjust for item difficulty or selection.

\begin{center}\begin{minipage}{\linewidth}\centering\captionof{table}{\textbf{Diagnostic-to-Repair linkage, Qwen3.5-4B.} A denotes Repair accuracy, R rescue conditional on wrong Direct, and L regression conditional on correct Direct. Intervals are 95\% family bootstrap for the given rate.}\label{tab:17}
\begingroup
\small\setlength{\tabcolsep}{4pt}\renewcommand{\arraystretch}{1.13}
\adjustbox{max width=\linewidth}{\begin{tabular*}{\linewidth}{@{\extracolsep{\fill}}lrrrr@{}}\toprule
Group & Metric & Count & Families & 95\% interval (\%)\\
\midrule
All Direct errors & R & 295/434 & 369 & [63.4, 72.4]\\
Three probes correct, Direct wrong & R & 159/212 & 180 & [68.9, 80.8]\\
Any of three probes wrong, Direct wrong & R & 136/222 & 189 & [54.7, 67.6]\\
Four probes correct, Direct wrong & R & 101/133 & 123 & [68.7, 82.9]\\
Any of four probes wrong, Direct wrong & R & 194/301 & 262 & [58.9, 69.9]\\
Visual interference, all matched cases & A & 44/56 & 56 & [67.9, 89.3]\\
Visual interference, Direct wrong & R & 22/31 & 31 & [54.8, 87.1]\\
Interference, three probes correct, Direct wrong & R & 13/17 & 17 & [52.9, 94.1]\\
Interference, four probes correct, Direct wrong & R & 8/11 & 11 & [45.5, 100.0]\\
Direct returns the other object's color & R & 134/186 & 180 & [65.6, 78.3]\\
Same, three probes correct & R & 94/119 & 116 & [71.2, 86.0]\\
Same, four probes correct & R & 56/72 & 72 & [68.1, 87.5]\\
Interference, Image + Facts returns other color & A & 35/45 & 45 & [64.4, 88.9]\\
Same, Direct wrong & R & 16/23 & 23 & [47.8, 87.0]\\
Direct correct & L & 124/726 & 579 & [14.3, 19.9]\\
Direct and three probes correct & L & 82/445 & 326 & [14.7, 22.3]\\
Direct and four probes correct & L & 68/350 & 260 & [15.1, 23.8]\\
\bottomrule\end{tabular*}}\endgroup
\end{minipage}\end{center}

\paragraph{Supplementary numerical details (Secs. 3--6).} SideBind retains 570 LEFT and 590 RIGHT questions. Qwen3.5-4B answers 1,177/1,506 color probes, 617/753 relation probes, 793/1,160 identity probes and 726/1,160 composition questions correctly. The GQA-Sub sample spans 776 base questions and 125 images. Of the 91 Qwen3.5-4B image-induced errors, 72 return the non-target color, 18 a third color and one an invalid or ambiguous answer. Reversal yields 158/200 image-plus-facts and 194/200 facts-only correct answers (original image-plus-facts: 109/200; exact paired $p=5.60\times10^{-8}$ for the image-plus-facts comparison). It recovers 66 and regresses on 17; 11 of 15 new interference errors return the newly first-mentioned color. The external sample has 287 questions per direction, 692 from PACO and 456 from matched MultihopSpatial images. The first-failure analysis covers 2,091 incorrect finals, including 263 (12.6\%) at final answer generation. Downstream latency ranges in seconds/question: Repair 0.72--4.00, CCoT 7.14--54.66, Direct 0.51--2.86; shared proposal generation takes 300.2 seconds for 574 questions.

\section{Implementation, Cost, and Workflow}
\textbf{Detector and selector.} The checkpoint is \url{https://huggingface.co/openmmlab-community/mm_grounding_dino_large_all}. We use box and text thresholds of 0.25 and keep up to 16 candidates in native-score order, with original indices breaking score ties. Selection grids have four columns of 224-pixel tiles with a 28-pixel number strip, and crop aspect ratio is preserved. An invalid selection falls back to the best native score, then the leftmost position and index. An empty candidate pool counts as a grounding failure.

The selector asks ``Which numbered crop best matches: [referent]? Answer only the number.'' The cropped-attribute call asks for the color of the main object or region and restricts the answer to the eleven labels. Both crops, selector attempts, detector queries and final calls contribute to system cost. The large-all detector includes Objects365V2, OpenImagesV6 and additional grounded detection pretraining \cite{ref28}. Disjointness from benchmark images remains unverified.

\textbf{Attribute, geometry and serialization.} We round and clip the selected rectangle and read the main object or region color from the crop. External tasks ask for dominant color. Geometry uses the requested axis and a normalized tie tolerance of $10^{-9}$. Unavailable target or attribute information is serialized as unknown. The final prompt contains the original question, \texttt{Acquired visual facts:}, \texttt{[TARGET ENTITY]} and \texttt{[TARGET ATTRIBUTE] color =}. The entity field uses the role letter on SideBind and the referent phrase on external joint questions.

\textbf{Inference cost.} Table~\ref{tab:18} reports downstream serialized timings on one NVIDIA L20 for the horizontal subset, excluding model loading. Shared proposal generation takes 300.2 s for 574 questions and is excluded from SoM-adapt and Repair. These measurements do not represent fresh end-to-end latency.

\begin{center}\begin{minipage}{\linewidth}\centering\captionof{table}{\textbf{Horizontal downstream wall time in seconds (seconds/question).} Shared detector time is separate.}\label{tab:18}
\begingroup
\small\setlength{\tabcolsep}{4pt}\renewcommand{\arraystretch}{1.13}
\adjustbox{max width=\linewidth}{\begin{tabular*}{\linewidth}{@{\extracolsep{\fill}}lrrrr@{}}\toprule
Backbone & Direct & CCoT & SoM-adapt & Repair\\
\midrule
Qwen3.5-4B & 1280.5 (2.23) & 31372.1 (54.66) & 5183.6 (9.03) & 2192.7 (3.82)\\
Qwen3.5-9B & 1641.3 (2.86) & 27647.8 (48.17) & 2277.7 (3.97) & 2296.0 (4.00)\\
Qwen3-VL-4B & 293.6 (0.51) & 12424.7 (21.65) & 1055.6 (1.84) & 411.3 (0.72)\\
Qwen3-VL-8B & 313.4 (0.55) & 15923.7 (27.74) & 1227.8 (2.14) & 591.4 (1.03)\\
InternVL3.5-8B & 1633.5 (2.85) & 7118.7 (12.40) & 2456.9 (4.28) & 2236.8 (3.90)\\
LLaVA-NeXT-7B & 535.4 (0.93) & 4095.8 (7.14) & 929.0 (1.62) & 721.0 (1.26)\\
\bottomrule\end{tabular*}}\endgroup
\end{minipage}\end{center}

\textbf{Workflow validation.} DeepSeek-V4.1-Flash follows nine tool calls: ground A/B, select A/B, read A/B, geometry, state and final. With fixed tool responses from Repair and a deterministic final handoff, all 1,734 questions match the required sequence and final state without tool errors. This evaluates orchestration independently of visual execution.

\begin{center}\begin{minipage}{\linewidth}\centering\captionof{table}{\textbf{Workflow validation with fixed tool responses.}}\label{tab:19}
\begingroup
\small\setlength{\tabcolsep}{4pt}\renewcommand{\arraystretch}{1.13}
\adjustbox{max width=\linewidth}{\begin{tabular*}{\linewidth}{@{\extracolsep{\fill}}lrrrr@{}}\toprule
Dataset & QA & Exact trace & State match & Tool errors\\
\midrule
SideBind & 1,160 & 1,160 & 1,160 & 0\\
PACO & 346 & 346 & 346 & 0\\
MultihopSpatial & 228 & 228 & 228 & 0\\
Total & 1,734 & 1,734 & 1,734 & 0\\
\bottomrule\end{tabular*}}\endgroup
\end{minipage}\end{center}

\section{Workflow Invocation Cost}
Table~\ref{tab:20} reports the cost of the nine-call DeepSeek-V4.1-Flash workflow separately from downstream inference. We ran the controller at temperature zero with thinking disabled, replayed recorded Repair outputs and used a deterministic final handoff. No detector, selector, attribute reader, or final-VLM inference was rerun. The controller completed 15,606 tool calls without error on the 1,734 replay questions in Table~\ref{tab:19}.

Across 1,734 questions, the complete replay took 877.8 s wall-clock (14 min 37.8 s), or 0.51 s per question of throughput under 12 concurrent requests. The sum of per-question elapsed times was 10,486.6 s (2 h 54 min 46.6 s), with mean 6.05 s, median 6.01 s, P95 7.18 s, and maximum 10.07 s. Wall-clock measures orchestration throughput; the cumulative value measures serial-equivalent request latency. Neither includes live perception or answer generation.
\begin{center}\begin{minipage}{\linewidth}\centering\captionof{table}{\textbf{Invocation-time comparison, extending Table~\ref{tab:18} with the workflow controller.} Panel A summarizes the serialized single-GPU measurements in Table~\ref{tab:18} over 574 horizontal questions and six backbones. Panel B reports the replayed DeepSeek workflow over 1,734 questions. Shared detector generation (300.2 s / 574 questions) is excluded from Panel A; Panel B is not a fresh end-to-end latency.}\label{tab:20}
\begin{minipage}[t]{.38\linewidth}\centering\textbf{A. Downstream inference}\par\smallskip

\begingroup
\small\setlength{\tabcolsep}{4pt}\renewcommand{\arraystretch}{1.13}
\adjustbox{max width=\linewidth}{\begin{tabular}{@{}lr@{}}\toprule
Method & s/question\\
\midrule
Direct & 0.51--2.86\\
CCoT & 7.14--54.66\\
SoM-adapt & 1.62--9.03\\
Repair & 0.72--4.00\\
\bottomrule\end{tabular}}\endgroup

\end{minipage}\hfill\begin{minipage}[t]{.59\linewidth}\centering\textbf{B. DeepSeek workflow (1,734 questions)}\par\smallskip

\begingroup
\small\setlength{\tabcolsep}{4pt}\renewcommand{\arraystretch}{1.13}
\adjustbox{max width=\linewidth}{\begin{tabular}{@{}lr@{}}\toprule
Metric & Value\\
\midrule
Questions / tool calls & 1,734 / 15,606\\
Datasets (SideBind / PACO / Multihop) & 1,160 / 346 / 228\\
Concurrency & 12\\
Wall-clock & 877.8 s (0.51 s/q)\\
Cumulative & 10,486.6 s (6.05 s/q)\\
Median / P95 / max & 6.01 / 7.18 / 10.07 s\\
Tool errors & 0\\
\bottomrule\end{tabular}}\endgroup

\end{minipage}\end{minipage}\end{center}

\clearpage
\section{Regression Analysis}
\textbf{First-failure attribution.} We examine paired regressions only (Direct correct, Repair incorrect), using the correctness labels of the main evaluation. The hierarchy assigns each case to one category: incorrect resolved target role (selection); correct role but target-box IoU below 0.5 (grounding); incorrect or unavailable crop color with a valid target box (attribute); invalid or tied box-center geometry (geometry); or an incorrect or invalid final answer despite a sufficient target state (final). Counts identify the first failed stage under this protocol; they do not isolate component-level causal effects.

\begin{center}\begin{minipage}{\linewidth}\centering\captionof{table}{\textbf{First failed stage for paired regressions across the two evaluation sets.} Rate is the percentage of Direct-correct answers that become incorrect under Repair. Counts are model-question pairs.}\label{tab:21}
\begingroup
\small\setlength{\tabcolsep}{4pt}\renewcommand{\arraystretch}{1.13}
\adjustbox{max width=\linewidth}{\begin{tabular*}{\linewidth}{@{\extracolsep{\fill}}lrrrrrrrr@{}}\toprule
Backbone & Direct correct & Regression & Rate (\%) & Selection & Grounding & Attribute & Geometry & Final\\
\midrule
\multicolumn{9}{l}{\textit{SideBind (1,160 questions)}}\\
Qwen3.5-4B & 726 & 124 & 17.1 & 25 & 54 & 45 & 0 & 0\\
Qwen3.5-9B & 781 & 125 & 16.0 & 34 & 53 & 38 & 0 & 0\\
Qwen3-VL-4B & 767 & 151 & 19.7 & 27 & 66 & 58 & 0 & 0\\
Qwen3-VL-8B & 770 & 145 & 18.8 & 27 & 58 & 60 & 0 & 0\\
InternVL3.5-8B & 759 & 174 & 22.9 & 34 & 63 & 77 & 0 & 0\\
LLaVA-NeXT-7B & 659 & 177 & 26.9 & 36 & 71 & 67 & 0 & 3\\
Total & 4462 & 896 & 20.1 & 183 & 365 & 345 & 0 & 3\\
\multicolumn{9}{l}{\textit{PACO + MultihopSpatial (1,148 questions)}}\\
Qwen3.5-4B & 517 & 149 & 28.8 & 40 & 41 & 56 & 0 & 12\\
Qwen3.5-9B & 580 & 180 & 31.0 & 31 & 48 & 66 & 0 & 35\\
Qwen3-VL-4B & 498 & 134 & 26.9 & 34 & 45 & 54 & 0 & 1\\
Qwen3-VL-8B & 481 & 143 & 29.7 & 26 & 33 & 53 & 0 & 31\\
InternVL3.5-8B & 439 & 151 & 34.4 & 16 & 40 & 77 & 0 & 18\\
LLaVA-NeXT-7B & 222 & 105 & 47.3 & 19 & 13 & 35 & 0 & 38\\
Total & 2737 & 862 & 31.5 & 166 & 220 & 341 & 0 & 135\\
\bottomrule\end{tabular*}}\endgroup
\end{minipage}\end{center}

\textbf{Regression structure.} Grounding is the largest single category on SideBind; attribute reading is the largest on the pooled external tasks. No regression is assigned first to invalid geometry. Attribute errors include unavailable or unparsed colors: for InternVL3.5-8B, these account for 58 of 77 SideBind attribute failures and 42 of 77 external attribute failures. All other backbones have zero such attribute-unknown regressions in this analysis.

\textbf{Final-state readout.} In the external evaluation, Qwen3.5-4B has 12 final-only regressions; all name the competing object and ten retain the correct color. Eleven are rightward questions and one is downward. In one case, the sufficient state specifies the plastic laptop computer and black, but the final answer is paper newspaper, white. This illustrates the remaining difficulty of following target-specific evidence on joint-answer tasks.


\begingroup\footnotesize
\begin{thebibliography}{99}
\bibitem{ref2} Jiyun Bae, Hyunjong Ok, Sangwoo Mo, and Jaeho Lee. Understanding the Effects of Distractors on Reasoning Vision-Language Models. In Proceedings of the 2026 Conference on Empirical Methods in Natural Language Processing, pages 25513--25542, 2026.
\bibitem{ref3} Mahtab Bigverdi, Zelun Luo, Cheng-Yu Hsieh, Ethan Shen, Dongping Chen, Linda G. Shapiro, and Ranjay Krishna. Perception Tokens Enhance Visual Reasoning in Multimodal Language Models. In CVPR, pages 3836--3845, 2025.
\bibitem{ref4} Kaustubh S. Bukkapatnam. The Compositional Grounding Gap: Why Vision-Language Models Fail at Relational Reasoning and How to Fix It. In Proceedings of the 4th Workshop on Advances in Language and Vision Research (ALVR), pages 287--293, 2026.
\bibitem{ref5} Declan Campbell, Sunayana Rane, Tyler Giallanza, Nicolò De Sabbata, Kia Ghods, Amogh Joshi, Alexander Ku, Steven M. Frankland, Thomas L. Griffiths, Jonathan D. Cohen, and Taylor Webb. Understanding the Limits of Vision Language Models Through the Lens of the Binding Problem. In NeurIPS, pages 113436--113460, 2024.
\bibitem{ref6} Nicolas Carion, Laura Gustafson, Yuan-Ting Hu, Shoubhik Debnath, Ronghang Hu, Didac Suris, Chaitanya Ryali, Kalyan Vasudev Alwala, Haitham Khedr, Andrew Huang, Jie Lei, Tengyu Ma, Baishan Guo, Arpit Kalla, Markus Marks, Joseph Greer, Meng Wang, Peize Sun, Roman Rädle, Triantafyllos Afouras, Effrosyni Mavroudi, Katherine Xu, Tsung-Han Wu, Yu Zhou, Liliane Momeni, Rishi Hazra, Shuangrui Ding, Sagar Vaze, Francois Porcher, Feng Li, Siyuan Li, Aishwarya Kamath, Ho Kei Cheng, Piotr Dollár, Nikhila Ravi, Kate Saenko, Pengchuan Zhang, and Christoph Feichtenhofer. SAM 3: Segment anything with concepts. In ICLR, 2026. arXiv:2511.16719.
\bibitem{ref7} Boyuan Chen, Zhuo Xu, Sean Kirmani, Brian Ichter, Dorsa Sadigh, Leonidas J. Guibas, and Fei Xia. SpatialVLM: Endowing Vision-Language Models with Spatial Reasoning Capabilities. In CVPR, pages 14455--14465, 2024.
\bibitem{ref10} Ailin Deng, Tri Cao, Zhirui Chen, and Bryan Hooi. Words or Vision: Do Vision-Language Models Have Blind Faith in Text? In CVPR, pages 3867--3876, 2025.
\bibitem{ref12} Tanmay Gupta and Aniruddha Kembhavi. Visual Programming: Compositional visual reasoning without training. In CVPR, pages 14953--14962, 2023.
\bibitem{ref13} Drew A. Hudson and Christopher D. Manning. GQA: A New Dataset for Real-World Visual Reasoning and Compositional Question Answering. In CVPR, pages 6700--6709, 2019.
\bibitem{ref14} Amirmohammad Izadi, Mohammadali Banayeeanzade, Fatemeh Askari, Ali Rahimiakbar, Mohammad Vahedi, Hosein Hasani, and Mahdieh Baghshah. Visual Structures Help Visual Reasoning: Addressing the Binding Problem in LVLMs. In NeurIPS, pages 162930--162968, 2025.
\bibitem{ref16} Chenchen Jing, Yunde Jia, Yuwei Wu, Xinyu Liu, and Qi Wu. Maintaining Reasoning Consistency in Compositional Visual Question Answering. In CVPR, pages 5099--5108, 2022.
\bibitem{ref17} Justin Johnson, Bharath Hariharan, Laurens van der Maaten, Li Fei-Fei, C. Lawrence Zitnick, and Ross Girshick. CLEVR: A Diagnostic Dataset for Compositional Language and Elementary Visual Reasoning. In CVPR, pages 2901--2910, 2017.
\bibitem{ref20} Ranjay Krishna, Yuke Zhu, Oliver Groth, Justin Johnson, Kenji Hata, Joshua Kravitz, Stephanie Chen, Yannis Kalantidis, Li-Jia Li, David A. Shamma, Michael S. Bernstein, and Fei-Fei Li. Visual Genome: Connecting Language and Vision Using Crowdsourced Dense Image Annotations. International Journal of Computer Vision, 123:32--73, 2017.
\bibitem{ref21} Youngwan Lee, Soojin Jang, Yoorhim Cho, Seunghwan Lee, Yong-Ju Lee, and Sung Ju Hwang. MultihopSpatial: Multi-hop compositional spatial reasoning benchmark for vision-language model. arXiv:2603.18892, 2026.
\bibitem{ref22} Tianle Li, Jihai Zhang, Yongming Rao, and Yu Cheng. Unveiling the Compositional Ability Gap in Vision-Language Reasoning Model. In NeurIPS, pages 126574--126592, 2025.
\bibitem{ref24} Shilong Liu, Zhaoyang Zeng, Tianhe Ren, Feng Li, Hao Zhang, Jie Yang, Qing Jiang, Chunyuan Li, Jianwei Yang, Hang Su, Jun Zhu, and Lei Zhang. Grounding DINO: Marrying DINO with Grounded Pre-Training for Open-Set Object Detection. In ECCV, 2024.
\bibitem{ref25} Yexin Liu, Zhengyang Liang, Yueze Wang, Xianfeng Wu, Feilong Tang, Muyang He, Jian Li, Zheng Liu, Harry Yang, Sernam Lim, and Bo Zhao. Unveiling the Ignorance of MLLMs: Seeing Clearly, Answering Incorrectly. In CVPR, pages 9087--9097, 2025.
\bibitem{ref27} Chancharik Mitra, Brandon Huang, Trevor Darrell, and Roei Herzig. Compositional Chain-of-Thought Prompting for Large Multimodal Models. In CVPR, pages 14420--14431, 2024.
\bibitem{ref28} \begingroup\raggedright MMDetection Contributors. MM Grounding DINO: Official implementation and pretrained models. \url{https://github.com/open-mmlab/mmdetection/tree/main/configs/mm_grounding_dino}, 2024. Checkpoint: \url{https://huggingface.co/openmmlab-community/mm_grounding_dino_large_all}.\par\endgroup
\bibitem{ref29} Pouya Pezeshkpour, Moin Aminnaseri, and Estevam Hruschka. Mixed Signals: Decoding VLMs' Reasoning and Underlying Bias in Vision-Language Conflict. In Findings of the Association for Computational Linguistics: EMNLP 2025, pages 24833--24848, 2025.
\bibitem{ref30} Khoi Pham, Kushal Kafle, Zhe Lin, Zhihong Ding, Scott Cohen, Quan Tran, and Abhinav Shrivastava. Learning To Predict Visual Attributes in the Wild. In CVPR, pages 13018--13028, 2021.
\bibitem{ref31} Ofir Press, Muru Zhang, Sewon Min, Ludwig Schmidt, Noah Smith, and Mike Lewis. Measuring and Narrowing the Compositionality Gap in Language Models. In Findings of the Association for Computational Linguistics: EMNLP 2023, pages 5687--5711, 2023. \url{https://doi.org/10.18653/v1/2023.findings-emnlp.378}.
\bibitem{ref32} Vignesh Ramanathan, Anmol Kalia, Vladan Petrovic, Yi Wen, Baixue Zheng, Baishan Guo, Rui Wang, Aaron Marquez, Rama Kovvuri, Abhishek Kadian, Amir Mousavi, Yiwen Song, Abhimanyu Dubey, and Dhruv Mahajan. PACO: Parts and attributes of common objects. In CVPR, pages 7141--7151, 2023.
\bibitem{ref34} Dídac Surís, Sachit Menon, and Carl Vondrick. ViperGPT: Visual Inference via Python Execution for Reasoning. In ICCV, pages 11888--11898, 2023.
\bibitem{ref35} Tristan Thrush, Ryan Jiang, Max Bartolo, Amanpreet Singh, Adina Williams, Douwe Kiela, and Candace Ross. Winoground: Probing Vision and Language Models for Visio-Linguistic Compositionality. In CVPR, pages 5238--5248, 2022.
\bibitem{ref36} Zeyu Wang and Xinming Xu. Knowing Isn't Always Saying: When Do Spatial Encodings Reach Answers in Vision-Language Models? arXiv:2608.22916, 2026.
\bibitem{ref37} Penghao Wu and Saining Xie. V*: Guided Visual Search as a Core Mechanism in Multimodal LLMs. In CVPR, pages 13084--13094, 2024.
\bibitem{ref38} Jianwei Yang, Hao Zhang, Feng Li, Xueyan Zou, Chunyuan Li, and Jianfeng Gao. Set-of-Mark Prompting Unleashes Extraordinary Visual Grounding in GPT-4V. arXiv:2310.11441, 2023.
\bibitem{ref40} Zhe Yu, Wenpeng Xing, Yunzhao Wei, Jie Chen, Hongzhi Wang, Xuyang Teng, and Meng Han. Composition Collapse: Stable Factual Knowledge Does Not Imply Compositional Reasoning. In Findings of the Association for Computational Linguistics: EMNLP 2026, pages 30070--30092, 2026.
\bibitem{ref41} Mert Yuksekgonul, Federico Bianchi, Pratyusha Kalluri, Dan Jurafsky, and James Zou. When and why vision-language models behave like bags-of-words, and what to do about it? In ICLR, 2023.
\bibitem{ref42} Yunan Zeng, Yan Huang, Jinjin Zhang, Zequn Jie, Zhenhua Chai, and Liang Wang. Investigating Compositional Challenges in Vision-Language Models for Visual Grounding. In CVPR, pages 14141--14151, 2024.
\bibitem{ref43} Zheyuan Zhang, Fengyuan Hu, Jayjun Lee, Freda Shi, Parisa Kordjamshidi, Joyce Chai, and Ziqiao Ma. Do Vision-Language Models Represent Space and How? Evaluating Spatial Frame of Reference under Ambiguities. In ICLR, 2025. Oral.
\bibitem{ref45} Beidi Zhao, Wenlong Deng, Xinting Liao, Yushu Li, Nazim Shaikh, Yao Nie, and Xiaoxiao Li. When RAG Hurts: Diagnosing and Mitigating Attention Distraction in Retrieval-Augmented LVLMs. In ICML, pages 161272--161290, 2026.
\bibitem{ref46} Xiangyu Zhao, Yicheng Chen, Shilin Xu, Xiangtai Li, Xinjiang Wang, Yining Li, and Haian Huang. An Open and Comprehensive Pipeline for Unified Object Grounding and Detection. arXiv:2401.02361, 2024.
\bibitem{ref47} Mona Gandhi, Cenk Merih Olcay, Kuan-Chieh Lo, Santiago Castro, Christopher W. Myers, and Srinivasan Parthasarathy. Where Does Composition Break? Diagnosing Vision-Language Models One Primitive at a Time. arXiv:2609.31456, 2026.
\bibitem{ref48} Yuanzhi Xu, Qian Gao, Jun Fan, Guohui Ding, Zhenyu Yang, Yuteng Xiao, and Sixue Lin. Diagnosing Dense Same-Class Attribute Misbinding in Large Vision-Language Models. arXiv:2608.16805, 2026.
\bibitem{ref49} Genpei Zhang. The Visual Insensitivity Gap: Diagnosing When Vision-Language Models Fail to Use Visual Evidence. arXiv:2609.00868, 2026.
\bibitem{ref50} Yingjin Song, Denis Paperno, and Albert Gatt. Who Is Left of Whom? Tracing Spatial Evidence and Role Binding in Relative-Position Reasoning. arXiv:2609.35486, 2026.
\bibitem{ref51} Marie Amale Huynh, Regev Cohen, Serena Yeung-Levy, and Sivan Doveh. Back to the Question: Tracing Visual Distraction Through Text Tokens. arXiv:2611.15039, 2026.
\bibitem{ref52} Hao Lyu, Zhixiao Shi, and Ping Wang. Seeing Is Not Checking: Multimodal Reasoning Models Trust What They Wrote Over What They See. arXiv:2611.40756, 2026.
\bibitem{ref53} L. D. M. S. Sai Teja, Ufaq Khan, N. Siva Gopala Krishna, Satyajit Tourani, Ashshak Sharifdeen, Fida Mohammad Thoker, Bernard Ghanem, and Muhammad Haris Khan. Composition, Not Conversation: VLMs Lose the Scene, Not the Thread. arXiv:2609.38368, 2026.
\bibitem{ref54} Muhammad Kamran Janjua, Hugo Silva, Di Niu, and Bahador Rashidi. Don't Show Pixels, Show Cues: Unlocking Visual Tool Reasoning in Language Models via Perception Programs. In CVPR, 2026. arXiv:2604.12896.
\bibitem{ref55} Haolin Yang, Wenshan Wu, Jin Jiang, Yu Cheng, Yan Xia, Ting Song, Yangyu Huang, Zhiliang Peng, Wenhui Wang, Hangbo Bao, Yuzhe Zhang, Wen-Da Wei, Tengchao Lv, Li Dong, Lei Cui, and Furu Wei. Vision-as-a-Tool: Visual Harness for Multimodal Agentic Coding. arXiv:2611.17797, 2026.
\bibitem{ref56} Minghong Wei, Pu Cao, Longteng Zhang, Qing Song, and Lu Yang. Recognition Gains, Compositional Gaps: Rethinking Spatial Reasoning in Vision-Language Models. arXiv:2612.00896, 2026.
\bibitem{ref57} Yuechen Xie, Xiaoyan Zhang, Yicheng Shan, Hao Zhu, Rui Tang, Rong Wei, Mingli Song, Yuanyu Wan, and Jie Song. SpatiaLQA: A Benchmark for Evaluating Spatial Logical Reasoning in Vision-Language Models. In CVPR, 2026. arXiv:2602.20901.
\bibitem{ref58} Weijia Zhang, Zijia Liu, Haoru Li, Haoqi Chen, and Jiaxuan You. SeeingEye: Agentic Information Flow Unlocks Multimodal Reasoning in Text-only LLMs. arXiv:2510.25092, 2025.
\bibitem{ref59} Zhaonan Li, Shijie Lu, Fei Wang, Jacob Dineen, Xiao Ye, Zhikun Xu, Siyi Liu, Young Min Cho, Bangzheng Li, Daniel Chang, Kenny Nguyen, Qizheng Yang, Muhao Chen, and Ben Zhou. Unbiased Visual Reasoning with Controlled Visual Inputs. arXiv:2512.22183, 2025.
\bibitem{ref60} Qwen Team. Qwen3.5-4B and Qwen3.5-9B model cards, 2026. \url{https://huggingface.co/Qwen/Qwen3.5-4B}; \url{https://huggingface.co/Qwen/Qwen3.5-9B}.
\bibitem{ref61} Qwen Team. Qwen3-VL Technical Report. arXiv:2511.21631, 2025.
\bibitem{ref62} OpenGVLab. InternVL3.5: Advancing Open-Source Multimodal Models in Versatility, Reasoning, and Efficiency. arXiv:2508.18265, 2025.
\bibitem{ref63} LLaVA Team. LLaVA-NeXT: Improved reasoning, OCR, and world knowledge. Project release, 2024. \url{https://llava-vl.github.io/blog/2024-01-30-llava-next/}.
\bibitem{ref64} DeepSeek. DeepSeek-V4.1-Flash: Smarter, Faster, More Efficient. Official release documentation, 2026. \url{https://www.deepseek.com/en/news/deepseek-v4-1-flash/}.
\bibitem{ref65} OpenAI. GPT-6.1 Sol model documentation, 2026. \url{https://developers.openai.com/api/docs/models/gpt-6.1-sol}.
\end{thebibliography}\endgroup
\end{document}